\PassOptionsToPackage{hyperfootnotes=false}{hyperref}
\documentclass[a4paper,fleqn]{cas-dc}
\usepackage[american]{babel}
\usepackage{csquotes}
\usepackage{xurl}
\usepackage[backend=biber,style=apa,sorting=apa,sortcites=true,doi=true,url=false]{biblatex}
\DeclareFieldFormat{doi}{\mbox{\href{https://doi.org/#1}{\nolinkurl{https://doi.org/#1}}}\nopunct}
\AtBeginBibliography{\hypersetup{urlcolor=black}\raggedright\setlength{\emergencystretch}{2em}}
\usepackage{adjustbox}
\usepackage{tabularx}
\usepackage{pifont}
\usepackage{enumitem}
\usepackage{caption}
\usepackage{microtype}
\usepackage{placeins}
\usepackage{needspace}
\usepackage{float} 
\usepackage{flushend}
\newcolumntype{Y}{>{\centering\arraybackslash}X}
\newcolumntype{Q}[1]{>{\centering\arraybackslash}p{#1}}
\newcolumntype{P}[1]{>{\raggedright\arraybackslash}p{#1}}

\newcommand{\datasetrotlabel}[1]{\raisebox{-1.0ex}{\rotatebox[origin=c]{90}{\makebox[0pt][c]{#1}}}}

\graphicspath{{./}}

\makeatletter
\ExplSyntaxOn
\keys_set:nn { stm / mktitle } { nologo }
\RenewDocumentCommand \stmauthors { }
  {
    \group_begin:
    \stmAuthorSetup { type = authors }
    \l_stm_au_setup_tl
    \par \vskip\l_stm_augroup_before_dim
    \l_stm_augroup_align_tl
    \l_stm_augroup_size_tl
    \l_stm_augroup_shape_tl
    \l_stm_augroup_weight_tl
    \color{ \l_stm_augroup_color_tl }
    \bool_if:NTF \g_stm_augr_bool
      { \seq_use:Nn \g_stm_augr_seq { \par } }
      {
        \seq_use:cnnn { g_stm_au\int_use:N\g_stm_augr_int _seq }
          { ,~ } { ,~ } { ,~ }
      }
    \par\vskip\l_stm_augroup_after_dim
    \group_end:
  }
\exp_args:Nc \patchcmd { environment~Abstract~code }
  { \hbox_to_wd:nn { \z@ } { \box \g_stm_key_box } }
  { \hbox_to_wd:nn { \z@ } { \box \g_stm_key_box \tex_hss:D } }
  { }
  { \PackageError{fuexomlp}
      {CAS~abstract~compatibility~patch~failed}{} }
\NewCommandCopy \FuExoOriginalPrintOrcid \printorcid
\RenewDocumentCommand \printorcid { }
  { \seq_if_empty:NF \g_stm_orcid_seq { \FuExoOriginalPrintOrcid } }
\cs_set:Npn \__first_footerline:
  { \group_begin: \small \sffamily \__short_authors: \enspace \textbar \enspace
    \rmfamily \itshape FuExoMLP \enspace \textendash \enspace Preprint \group_end: }
\ExplSyntaxOff
\makeatother

\addto\captionsamerican{}
\hypersetup{linkcolor=blue,citecolor=blue,urlcolor=blue,filecolor=blue,bookmarksnumbered=true,bookmarksopen=false}

\DeclareRobustCommand{\TableRef}[2][]{\hyperref[#2]{\mbox{Table}~\ref*{#2}#1}}
\DeclareRobustCommand{\FigureRef}[2][]{\hyperref[#2]{Fig.~\ref*{#2}#1}}
\DeclareRobustCommand{\SectionRef}[1]{\hyperref[#1]{Section~\ref*{#1}}}
\DeclareRobustCommand{\AppendixRef}[1]{\hyperref[#1]{Appendix~\ref*{#1}}}
\DeclareRobustCommand{\AppendixRefParen}[1]{\hyperref[#1]{(Appendix~\ref*{#1})}}
\DeclareRobustCommand{\AppendixRangeRef}[2]{\hyperref[#1]{Appendices~\ref*{#1}--\ref*{#2}}}

\makeatletter
\renewcommand\sectionfont{\normalfont\rmfamily\fontsize{10pt}{12pt}\bfseries\selectfont}
\renewcommand\ssectionfont{\normalfont\rmfamily\fontsize{10pt}{12pt}\mdseries\itshape\selectfont}
\renewcommand\sssectionfont{\normalfont\rmfamily\fontsize{10pt}{12pt}\mdseries\itshape\selectfont}
\ExplSyntaxOn
\cs_set:Npn \__make_tbl_caption:nn #1#2
  {
    \l_tbl_align_tl
    \skip_vertical:N \l_tbl_abovecap_skip
    \parbox{\l_tbl_width_dim}
      {\normalfont\rmfamily\small\rightskip=0pt
       \textbf{#1}\par\nobreak #2\par\vskip4pt}
    \skip_vertical:N \l_tbl_belowcap_skip
  }
\cs_set:Npn \__make_fig_caption:nn #1#2
  {
    \l_fig_align_tl
    \skip_vertical:N \l_fig_abovecap_skip
    \parbox{\l_fig_width_dim}
      {\normalfont\rmfamily\small\rightskip=0pt
       \textbf{#1.}~\ignorespaces #2\par}
    \skip_vertical:N \l_fig_belowcap_skip
  }
\ExplSyntaxOff
\makeatother

\begin{document}
\shorttitle{}
\shortauthors{C. Shi et al.}
\title[mode=title]{FuExoMLP: Lightweight state-conditioned mapping of future covariates for time series forecasting}
\author[1,2]{Chenhao Shi}
\ead{chshi1@bjtu.edu.cn}
\author[1,2]{Chun Zhang}
\cormark[1]
\ead{chzhang1@bjtu.edu.cn}
\author[1,2]{Wenhao Zhang}
\ead{zhveh777@bjtu.edu.cn}
\author[3]{Guozhen Zhang}
\ead{zgz18@tsinghua.org.cn}
\author[1,2]{Shaoxiong Pang}
\ead{sxpang@bjtu.edu.cn}
\author[4]{Yuhan Wu}
\ead{wuyuhan@zstu.edu.cn}
\author[1,2]{Changxia Gao}
\ead{chxiag@bjtu.edu.cn}
\author[5]{Qingsong Wen}
\ead{qingsongedu@gmail.com}
\author[1,2]{Ke Xiong}
\ead{kxiong@bjtu.edu.cn}
\cortext[cor1]{Corresponding author.}

\affiliation[1]{organization={School of Computer Science and Technology, Beijing Jiaotong University},
  city={Beijing}, postcode={100044}, country={China}}
\affiliation[2]{organization={Engineering Research Center of Network Management Technology for High-Speed Railway of Ministry of Education, Beijing Jiaotong University},
  city={Beijing}, postcode={100044}, country={China}}
\affiliation[3]{organization={Department of Electronic Engineering, Tsinghua University},
  city={Beijing}, postcode={100084}, country={China}}
\affiliation[4]{organization={School of Computer Science and Technology, Zhejiang Sci-Tech University},
  city={Hangzhou}, postcode={310018}, country={China}}
\affiliation[5]{organization={Squirrel Ai Learning}, city={Bellevue}, state={WA}, postcode={98004}, country={USA}}
\setlength{\dbltextfloatsep}{12pt plus 2pt minus 2pt}
\setlength{\textfloatsep}{12pt plus 2pt minus 2pt}
\setlength{\floatsep}{10pt plus 2pt minus 2pt}
\setlength{\dblfloatsep}{10pt plus 2pt minus 2pt}
\begin{abstract}
In Time Series Forecasting with Exogenous Variables (TSF-X), future covariates may be known or supplied as forecasts; many models process the full future sequence jointly, leaving open when step-wise covariates suffice and how recent target states shape responses. We propose FuExoMLP, a lightweight Multilayer Perceptron (MLP) forecaster separating historical trajectory projection from horizon-local future mapping: a shared mapper acts step-wise on aligned covariates, optionally conditioned on a compact recent-state summary. This design models non-additive state--exogenous interactions at linear horizon complexity without cross-horizon coupling, supports a selectable time-aware candidate with fixed-weight branch fusion, and transfers as FuExoAdapter to other backbones. Theoretically, we establish conditional sufficiency for horizon-local inputs to preserve Bayes risk, quantify the squared-loss cost of locality, and characterize state-conditioned expressivity. Across 12 TSF-X datasets, FuExoMLP attains the best average ranks against nine baselines; horizon-local mapping outperforms a matched full-window mapper on 22/24 tasks (14/16 non-wind), and FuExoAdapter improves over MLP fusion on four backbones. In provincial day-ahead load forecasting, FuExoMLP cuts mean squared error by 21.7\% over the dual-correlation baseline DAG and reduces training step time nearly sevenfold.\newline
Code will be open-sourced upon acceptance.
\par\vspace{-\baselineskip}
\end{abstract}
\maketitle
\hypersetup{pdfauthor={Chenhao Shi, Chun Zhang, Wenhao Zhang, Guozhen Zhang, Shaoxiong Pang, Yuhan Wu, Changxia Gao, Qingsong Wen, Ke Xiong},pdftitle={FuExoMLP: Lightweight state-conditioned mapping of future covariates for time series forecasting},pdfsubject={Time series forecasting},pdfcreator={pdfLaTeX}}

\section{Introduction}
\label{sec:introduction}

Time series forecasting supports decision-making in electricity \parencite{zhu2023eforecaster,ji2025wtcipst,dong2025stelf}, transportation \parencite{fan2025mvstd,yu2022trainload}, energy consumption and renewable generation \parencite{wang2020deeppipe,liu2025pvchannel,jorgensen2025nabqr,fang2026pvheterogeneity}, weather prediction \parencite{yu2025precipitation,zhang2025dsanetweather}, and crop-yield estimation \parencite{zhong2025psnet}. Across these domains, dependence on external conditions such as weather, supply--demand dynamics, and operational plans motivates Time Series Forecasting with Exogenous Variables (\mbox{TSF-X}). Over the prediction window, covariates may be known or supplied as forecasts; in day-ahead load forecasting, for example, recent demand pairs with next-day weather forecasts at each interval. We study how to use such future covariates with the historical target series.

Multi-horizon forecasters combine target history and future covariates in distinct ways (\TableRef{tab:method_positioning}): MQ-RNN \parencite{mqrnn2017} pairs recurrent history encodings with the full future sequence; TiDE \parencite{tide2023} decodes each step from a global encoding, aligned covariates, and a linear history residual; and DAG \parencite{dag2026} models temporal and channel correlations. Although these models inject target history in different ways, each lets future covariates at one step affect forecasts at others. This raises two design questions: when cross-step mixing of future inputs is needed for efficient forecasting, and how recent target states should shape responses to aligned future conditions.

\begin{table*}[width=\textwidth,pos=tp]
\rmfamily\footnotesize
\centering
\caption{Future-exogenous mapping and historical conditioning in representative forecasting methods.}
\label{tab:method_positioning}
\footnotesize
\setlength{\tabcolsep}{5pt}
\renewcommand{\arraystretch}{1.16}
\begin{tabularx}{\textwidth}{@{}P{0.14\textwidth}>{\raggedright\arraybackslash}X>{\raggedright\arraybackslash}X@{}}
\toprule
\textbf{Method} & \textbf{Future-exogenous mapping} & \textbf{Historical information pathway}\\
\midrule
MQ-RNN & Global history--future context $\to$ shared step-wise decoding & Recurrent history encoding in global and step-level contexts\\
\addlinespace[2pt]
TiDE & Global encoding $\to$ per-step decoding with aligned covariates & Global history encoding plus a linear history-to-horizon skip\\
\addlinespace[2pt]
TimeXer & Exogenous variate tokens $\to$ cross-attention via the \mbox{global target token} & Historical target patches and a global target token\\
\addlinespace[2pt]
DAG & Future-sequence tokens with channel-correlation injection & Historical target patches with temporal-correlation injection\\
\addlinespace[2pt]
CrossLinear & No native future-exogenous path & Cross-correlation embedding of historical target and covariates\\
\addlinespace[2pt]
XLinear & No native future-exogenous path & Global target token with temporal and variate gates\\
\midrule
\textbf{FuExoMLP} & \textbf{Aligned-step input $\to$ shared horizon-local mapping} & \textbf{Separate historical-trajectory branch; independently configured optional recent-state window}\\
\bottomrule
\end{tabularx}
\begin{minipage}{0.98\textwidth}
\footnotesize
\emph{Note:} Entries summarize the cited architectures. In our experiments, baselines without a native future-input path receive the same future covariates through ordinary MLP fusion.
\end{minipage}
\end{table*}

First, computational costs accumulate under periodic retraining and rolling forecasting across sites, markets, and horizons. Compact linear and Multilayer Perceptron (MLP) forecasters, including sparse and frequency-domain variants, capture temporal relations effectively \parencite{dlinear2023,sparsetsf2024,tsmixer2023,frets2023}, and CrossLinear and XLinear extend them to historical endogenous--exogenous interactions \parencite{crosslinear2025,xlinear2026}. When future covariates align with target steps---such as next-day weather forecasts for each load interval---a shared mapper can process each step independently from its aligned covariates (horizon-local mapping). By contrast, full-window mapping feeds the entire future sequence jointly to mix inputs across all steps, broadening the interaction scope without ensuring accuracy gains. We examine whether restricting direct cross-horizon mixing yields a compact, effective future mapper alongside a separate historical trajectory branch.

Second, target history informs both the baseline trajectory and state-dependent responses to future conditions. Consider an identical noon temperature shift under rising versus falling recent demand: an additive model summing separate history and weather terms predicts different load levels, yet alters both forecasts by the same amount. Conditioning the weather-to-load mapper on recent demand allows the adjustment magnitude to vary with state. Because capturing this dependence may require a different history length than predicting the full trajectory, we introduce a compact, optional state window configured independently of the main lookback.

To address both questions for TSF-X tasks with aligned future covariates, we propose FuExoMLP, a lightweight MLP forecaster separating these two historical roles while keeping future mapping horizon-local. The Endogenous Trajectory Projector (ETP) predicts a baseline trajectory from target history, while the State-Conditioned Future Mapper (SCFM) applies a shared mapper to each aligned future exogenous vector, optionally conditioned on a compact recent-state summary. In parallel, the Selective Future-Time Adapter (SFTA) adds an optional time-aware candidate from future calendar features before fixed-weight fusion combines both branches. This decoupled design scales linearly with the horizon and transfers as an adapter to other backbones.

\begin{figure}[width=\columnwidth,pos=tp,abovecap=3pt,belowcap=3pt]
\rmfamily
\centering
\includegraphics[width=0.95\linewidth]{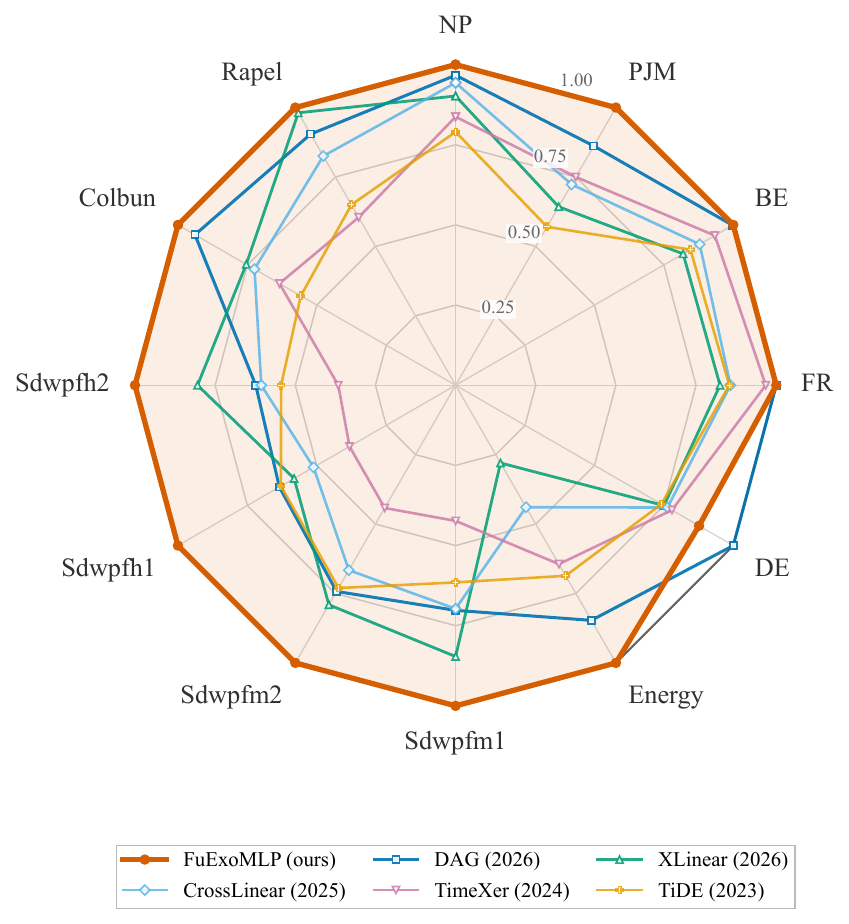}
\caption{Dataset-level MSE overview for FuExoMLP and five representative baselines. Each score is the lowest MSE among the six displayed methods divided by that method's MSE, using the mean over two horizons per dataset; higher is better.}
\label{fig:overview}
\end{figure}

\Needspace{4\baselineskip}
Our contributions are as follows.
\begin{itemize}[leftmargin=1.2em,itemsep=0.1em,topsep=0.2em]
  \item We propose FuExoMLP, a decoupled lightweight MLP architecture for TSF-X with aligned future covariates. It separates target-history trajectory projection (ETP) from shared horizon-local future mapping (SCFM), uses an independently configured compact state window to capture non-additive state--exogenous responses, and integrates a selectable calendar branch (SFTA) via fixed-weight branch fusion at linear horizon complexity.
  \item We generalize the future branch into FuExoAdapter, a plug-and-play module for historical-input backbones, and establish boundaries for horizon-local design: we derive a sufficient condition for preserving Bayes risk, quantify the squared-loss cost of locality, characterize state-conditioned expressivity, and pair these analyses with cross-horizon and task-regime diagnostics for configuring energy forecasting systems.
  \item Under matched parameters and computation, horizon-local mapping outperforms a full-window mapper in Mean Squared Error (MSE) and Mean Absolute Error (MAE) on 22/24 tasks, and additive controls verify state--exogenous gains. Across 12 TSF-X datasets, FuExoMLP leads in MSE on 11 (\FigureRef{fig:overview}) and in MAE on 9, transfers to four backbones as FuExoAdapter, and cuts provincial load MSE by 21.7\% over DAG at much lower cost.
\end{itemize}

\makeatletter
\let\FuExoRegularSection\section
\renewcommand\section{\@startsection{section}{1}{\z@}%
  {6pt \@plus 2\p@ \@minus 2\p@}{4\p@}%
  {\sectionfont\raggedright\hst[13pt]}}
\section{Related work}
\let\section\FuExoRegularSection
\makeatother
\label{sec:related}

\subsection{Lightweight time series forecasting}
To reduce the parameter and compute overhead of heavy sequence architectures, lightweight forecasters rely on structured temporal mappings and compact feature interactions. Linear, sparse-linear, and periodic models---such as DLinear \parencite{dlinear2023}, SparseTSF \parencite{sparsetsf2024}, CycleNet \parencite{cyclenet2024}, and TimeBase \parencite{timebase2025}---capture dominant temporal patterns with minimal parameterization. N-BEATS \parencite{nbeats2020} and NHITS \parencite{nhits2023} apply basis expansion and hierarchical interpolation, with an adaptive N-BEATS variant for load forecasting \parencite{zhang2026adaptivenbeats}. MLP and frequency-domain designs---including LightTS \parencite{lightts2022}, TSMixer \parencite{tsmixer2023}, FreTS \parencite{frets2023}, TimeMixer \parencite{wang2024timemixer}, and Kolmogorov--Arnold network-based frequency decomposition in TimeKAN \parencite{timekan2025}---broaden compact temporal mixing.

In multivariate forecasting, TimePro \parencite{timepro2025}, CMoS \parencite{cmos2025}, and SOFTS \parencite{han2024softs} capture cross-variate dependencies at low cost, while LightFreq \parencite{wu2026lightfreq} learns adaptive frequency features and multiscale state-space models \parencite{hao2026lsm} provide compact temporal layers. Traffic models similarly reduce cost via spatiotemporal distillation in LightST \parencite{lightst2025} and spectral graph attention with long-term trends in STWave+ \parencite{fang2024stwaveplus}.

Within TSF-X, CrossLinear \parencite{crosslinear2025} and XLinear \parencite{xlinear2026} extend compact linear and MLP modeling to historical endogenous--exogenous interactions via cross-correlation embeddings and global-token mixing, without a native future-covariate path. When future covariates are available, a key question is how they should interact with the target history.

\subsection{Future covariate mapping and state conditioning}

Across diverse forecasting domains, future covariates over the prediction horizon are widely used: load forecasting uses weather and calendar variables \parencite{automl_load2024}, wind power forecasting relies on numerical weather prediction (NWP) data \parencite{chen2014windgp,jonkers2024wind,wind_seamless2025}, and several works combine weather forecasts with past power via multimodal fusion, ensembles, or NWP refinement \parencite{m2wllm2025,lee2014windensemble,xu2025patchtstgru}. For solar irradiance, SatSolarCast \parencite{dai2026satsolarcast} aligns historical satellite and irradiance measurements, while weather models adopt mixtures of experts in EWMoE \parencite{ewmoe2024} or spatiotemporal contrastive and contextual self-supervision in meteorological forecasting \parencite{gong2024weather}.

Among multi-horizon forecasters with future covariates, a central distinction is how future inputs interact with historical context. MQ-RNN \parencite{mqrnn2017} merges recurrent history encodings with the full future window in a global MLP before shared local decoding; similarly, TiDE \parencite{tide2023} globally encodes past and future covariates before decoding each step with aligned covariates and a linear residual. DAG \parencite{dag2026} and GCGNet \parencite{gcgnet2026} model temporal and channel correlations differently: DAG injects them into separate branches, whereas GCGNet models them jointly via variational generation, graph-consistent alignment, and refinement. In TimeXer \parencite{timexer2024}, a global target token attends to exogenous tokens that can include future covariates, while ConEm \parencite{nguyen2025conem} fuses external contextual embeddings with temporal dynamics in encoder--decoder forecasting architectures.

Although MQ-RNN and TiDE decode each step separately, their global encodings still allow future covariates at one step to affect forecasts at others. By contrast, FuExoMLP restricts each future covariate vector to its own step and optionally conditions the shared mapper on a recent-state summary with an independently chosen window.

\section{Methodology}
\label{sec:methodology}

\begin{figure*}[width=\textwidth,pos=tp]
\rmfamily
  \centering
  \includegraphics[width=\textwidth]{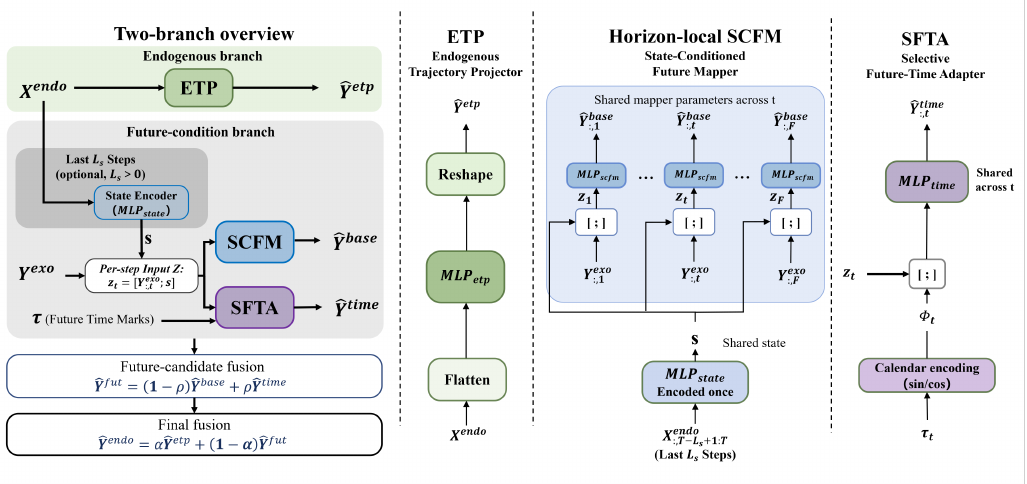}
\caption{FuExoMLP architecture. ETP predicts an endogenous trajectory; SCFM and SFTA produce base and time-aware future-condition candidates. The task-level fixed coefficients \(\rho\) and \(\alpha\) control future-candidate and final fusion. The right panels detail each module; \([\,;\,]\) denotes feature concatenation. SCFM encodes the recent state \(s\) once and maps \(z_t=[Y^{exo}_{:,t};s]\) independently with parameters shared over \(t\); \(s\) is omitted when \(L_s=0\). SFTA reuses \(z_t\), augments it with calendar features \(\Phi_t\), and uses separate parameters. The time-aware candidate can be omitted when \(\rho=0\).}
  \label{fig:architecture}
\end{figure*}

As shown in \FigureRef{fig:architecture}, FuExoMLP decouples historical trajectory projection (ETP) from horizon-local future mapping (SCFM and SFTA), sharing mapper parameters across forecast steps with optional recent-state conditioning.

\subsection{Problem definition}
Given a historical endogenous sequence $X^{endo}\in\mathbb{R}^{N\times T}$, historical exogenous variables $X^{exo}\in\mathbb{R}^{D\times T}$, and future covariates $Y^{exo}\in\mathbb{R}^{D\times F}$ supplied over the forecast horizon, the task is to predict the future target sequence $Y^{endo}\in\mathbb{R}^{N\times F}$. Here $N$, $D$, $T$, and $F$ denote the number of target variables, the number of exogenous variables, the lookback length, and the forecasting horizon, respectively. All evaluated benchmarks predict a single target ($N=1$) given multiple exogenous covariates; throughout, $[a;b]$ denotes concatenation along the feature axis.

FuExoMLP uses past target observations and supplied future covariates to generate the forecast
\begin{equation}
  \hat{Y}^{endo}=\mathcal{F}_{\theta}(X^{endo},Y^{exo}),
\end{equation}
where $\theta$ denotes model parameters and dependence on optional future calendar marks is omitted for brevity. Historical exogenous inputs $X^{exo}$ are excluded from this path and evaluated separately in \AppendixRef{app:hist_exog}.

\subsection{Two-branch MLP architecture}
The endogenous branch predicts a candidate trajectory $\hat{Y}^{etp}$ from target history, whereas the future-condition branch maps prediction-window covariates to a candidate $\hat{Y}^{fut}$, optionally using recent-state and calendar features. The two trajectories are combined as
\begin{equation}
  \hat{Y}^{endo}=\alpha\hat{Y}^{etp}+(1-\alpha)\hat{Y}^{fut},
  \label{eq:branch_fusion}
\end{equation}
where all three trajectories lie in $\mathbb{R}^{N\times F}$. The scalar $\alpha\in[0,1]$ is fixed for each dataset--horizon setting and controls the contribution of the endogenous branch.

ETP generates the full horizon in one pass by flattening the target history, applying an MLP, and reshaping its output:
\begin{equation}
  \hat{Y}^{etp}=\mathrm{Reshape}\left(\mathrm{MLP}_{etp}(\mathrm{Flatten}(X^{endo}))\right).
  \label{eq:etp}
\end{equation}
Each coordinate in the flattened vector corresponds to a specific target variable and time step, allowing the MLP to learn distinct weights across variables and lags.

\subsection{State-conditioned future mapper}
SCFM conditions each future-exogenous mapping on a compact recent target state. Let $L_s\in\{0,1,\ldots,T\}$ be the state-window length, configured per dataset--horizon task. When $L_s>0$, the last $L_s$ target observations are encoded as
\begin{equation}
  s=\mathrm{MLP}_{state}\left(\mathrm{Flatten}(X^{endo}_{:,T-L_s+1:T})\right),
  \label{eq:state_summary}
\end{equation}
where $s\in\mathbb{R}^{d_s}$ is a $d_s$-dimensional recent-state summary. The same summary is paired with each step's exogenous vector:
\begin{equation}
  z_t=[Y^{exo}_{:,t};s].
  \label{eq:step_input}
\end{equation}
When $L_s=0$, the summary is omitted and $z_t=Y^{exo}_{:,t}$. A shared MLP produces the base candidate $\hat{Y}^{base}\in\mathbb{R}^{N\times F}$:
\begin{equation}
  \hat{Y}^{base}_{:,t}=\mathrm{MLP}_{scfm}(z_t),\quad t=1,\ldots,F .
  \label{eq:scfm}
\end{equation}

With state conditioning, the predicted response to a given change in a future covariate can vary with recent target values. At each forecast step, SCFM uses only the covariates aligned with that step and the shared summary when enabled. Stacking all $F$ step inputs into a single batch evaluates the full horizon in parallel.

\subsection{Selective future-time adapter}
SFTA reuses the per-step inputs $Z=\{z_t\}_{t=1}^{F}$ and adds calendar information to form a separate candidate. For the future time mark $\tau_t$, we encode normalized calendar phases using fixed sine--cosine pairs:
\begin{equation}
  \Phi_t=\bigl[\sin(2\pi p_t^{(k)}),\cos(2\pi p_t^{(k)})\bigr]_{k=1}^{K},
  \label{eq:calendar_features}
\end{equation}
where $K$ is the number of calendar periods and $p_t^{(k)}$ is the phase of the $k$-th period, such as time of day, day of week, day of month, or day of year. The time-aware candidate is
\begin{equation}
  \hat{Y}^{time}_{:,t}=\mathrm{MLP}_{time}([z_t;\Phi_t]),\quad t=1,\ldots,F .
  \label{eq:time_candidate}
\end{equation}
The weights of $\mathrm{MLP}_{time}$ are shared across forecast steps but distinct from those of $\mathrm{MLP}_{scfm}$, isolating calendar encodings $\Phi_t$ within the time-aware branch while leaving the base exogenous mapping unchanged.

\subsection{Candidate fusion and training}
\label{sec:fusion_training}
Within the future-condition branch, the base and time-aware candidates are combined as
\begin{equation}
  \hat{Y}^{fut}=(1-\rho)\hat{Y}^{base}+\rho\hat{Y}^{time},
  \label{eq:future_fusion}
\end{equation}
where $\rho\in[0,1]$ controls the contribution of the time-aware candidate, with $\rho=0$ and $\rho=1$ selecting the base and time-aware candidates, respectively. Equation~\eqref{eq:branch_fusion} then combines $\hat{Y}^{fut}$ with the ETP prediction. For each dataset--horizon task, $\alpha$ and $\rho$ remain fixed across forecast origins, and zero-weight branches can be omitted. We denote the ETP and future-mapper hidden widths by $d_e$ and $d_f$, with task-specific MLP depths and widths.

We train FuExoMLP end to end by minimizing the per-sample MAE (L1) loss:
\begin{equation}
  \mathcal{L}=\frac{1}{NF}\sum_{i=1}^{N}\sum_{t=1}^{F}
  \left|Y^{endo}_{i,t}-\hat{Y}^{endo}_{i,t}\right|.
  \label{eq:training_loss}
\end{equation}
During training, this loss is averaged over the samples in each mini-batch to jointly optimize all active branches.


\section{Theoretical analysis}
\label{sec:theory}

\subsection{Conditional sufficiency of horizon-local inputs}
\label{sec:local_sufficiency}

We examine when covariates at other horizon steps help predict the target at step $t$ given a fixed historical representation and aligned-step inputs. We establish a sufficient condition for horizon-local inputs to preserve Bayes risk and quantify the excess risk under squared loss when full-window and local conditional means differ. For SFTA, calendar encodings enter both the condition and predictors; for SCFM, they are omitted throughout.

Let $s$ be the state summary in Eq.~\eqref{eq:state_summary} (or a constant when $L_s=0$), and let $\mathcal{H}=h(X^{endo})$ denote a fixed endogenous representation; FuExoMLP retains $\mathcal{H}=(\hat{Y}^{etp},s)$. For step $t$, let $Y^{exo}_{:,-t}$ and $\Phi_{-t}$ collect covariates and calendar features at other steps. Conditional horizon-locality assumes
\begin{equation}
  Y^{endo}_{:,t}\perp\left(Y^{exo}_{:,-t},\Phi_{-t}\right)
  \mid\left(\mathcal{H},Y^{exo}_{:,t},\Phi_t\right).
  \label{eq:conditional-horizon-locality}
\end{equation}
That is, given $\mathcal{H}$ and step-$t$ inputs, the target at step $t$ is conditionally independent of future conditions at other steps.

\noindent\textbf{Theorem 1 (Conditional sufficiency of horizon-local prediction).}
Assume finite second moments of $Y^{endo}$ for squared loss, or finite first moments for component-wise absolute loss. Under Eq.~\eqref{eq:conditional-horizon-locality} at every step, a horizon-local predictor attains the full-window Bayes risk. For step-separable losses,
\begin{equation}
\begin{aligned}
&\inf_f \mathbb{E}\sum_{t=1}^{F}
\ell\!\left(Y^{endo}_{:,t},
f_t(\mathcal{H},Y^{exo}_{:,1:F},\Phi_{1:F})\right)\\
&\quad=\inf_g \mathbb{E}\sum_{t=1}^{F}
\ell\!\left(Y^{endo}_{:,t},
g_t(\mathcal{H},Y^{exo}_{:,t},\Phi_t)\right),
\end{aligned}
\label{eq:horizon-local-risk}
\end{equation}
where $\ell$ is squared or component-wise absolute loss, and $f$ and $g$ range over measurable predictors using the indicated inputs. The proof is given in \AppendixRef{app:theory_proofs}.

\noindent\textbf{Proposition 1 (Squared-loss cost of horizon-local inputs).}
For squared loss with finite second moments, define
\begin{equation}
\begin{aligned}
m_t^{\mathrm{full}}
&=\mathbb{E}\!\left[Y^{endo}_{:,t}\mid
\mathcal{H},Y^{exo}_{:,1:F},\Phi_{1:F}\right],\\
m_t^{\mathrm{local}}
&=\mathbb{E}\!\left[Y^{endo}_{:,t}\mid
\mathcal{H},Y^{exo}_{:,t},\Phi_t\right].
\end{aligned}
\end{equation}
The corresponding summed Bayes risks satisfy
\begin{equation}
\mathcal{R}^{*}_{\mathrm{local}}
-\mathcal{R}^{*}_{\mathrm{full}}
=\sum_{t=1}^{F}
\mathbb{E}\!\left[
\left\|m_t^{\mathrm{full}}-m_t^{\mathrm{local}}\right\|_2^2
\right]\geq 0 .
\label{eq:horizon-local-excess-risk}
\end{equation}
Hence, horizon-local prediction preserves Bayes risk if and only if $m_t^{\mathrm{full}}=m_t^{\mathrm{local}}$ almost surely at every step. Equation~\eqref{eq:conditional-horizon-locality} is sufficient, whereas the risk identity holds without that assumption (\AppendixRef{app:theory_proofs}).

The analysis allows a distinct measurable predictor at each step given a fixed historical representation. In FuExoMLP, each future mapper shares parameters across forecast steps, and the model combines both branches through the fixed weight in Eq.~\eqref{eq:branch_fusion}; \SectionRef{sec:local_global} compares horizon-local and full-window mappers under matched parameters and computation.

\subsection{Structural properties}
Let $e=Y^{exo}_{:,t}$. Within a given MLP family, the state-conditioned function class contains the exogenous-only class, because setting the weights on $s$ to zero allows $f_{\theta}([e;s])$ to represent any exogenous-only mapping $g_{\phi}(e)$. The inclusion is strict on any product input domain containing distinct states that the MLP can distinguish \AppendixRefParen{app:theory_proofs}. \SectionRef{sec:state_interaction} examines how fitted models respond to the same exogenous change under different states and whether these responses improve test accuracy.

Equation~\eqref{eq:scfm} also defines the direct future-input dependence. With historical inputs, trained parameters, and normalization statistics fixed, each base prediction depends solely on its aligned same-step exogenous vector:
\begin{equation}
  \frac{\partial \hat{Y}^{base}_{:,t}}{\partial Y^{exo}_{:,u}}=0,\quad u\neq t .
  \label{eq:local_derivative}
\end{equation}
The Jacobian of the base forecast with respect to $Y^{exo}$ is therefore block diagonal across steps. Whereas Eq.~\eqref{eq:conditional-horizon-locality} states an assumption on the data distribution, Eq.~\eqref{eq:local_derivative} holds by construction in the network architecture.

SFTA shares this block-diagonal structure because it maps each step independently. Because ETP does not depend on $Y^{exo}$ and both fusion weights are fixed, the final forecast preserves direct horizon-local dependence, whereas a full-window mapper permits cross-step mixing.

\section{Experiments}
\label{sec:experiments}

\begin{table*}[width=\textwidth,pos=t]
  \centering
  \caption{Main forecasting results on 12 TSF-X datasets (FuExoMLP: seed 2021). Avg denotes the mean over both horizons for each dataset. Overall Avg covers all 24 tasks. First-place counts include ties across the 24 task rows and 12 Avg rows, excluding Overall Avg. Best and second-best results are shown in bold red and blue, respectively.}
  \label{tab:main}
  \rmfamily\fontsize{8pt}{9pt}\selectfont
  \setlength{\tabcolsep}{0.6pt}
  \renewcommand{\arraystretch}{1.04}
  \setlength{\aboverulesep}{0.4pt}
  \setlength{\belowrulesep}{1.8pt}
  \providecommand{\fullresdatasetlabel}[1]{\datasetrotlabel{#1}}
  \begin{tabularx}{\textwidth}{@{}Q{0.026\textwidth}Q{0.034\textwidth}*{20}{Y}@{}}
  \toprule
  \multicolumn{2}{c}{Models} & \multicolumn{2}{c}{FuExoMLP} & \multicolumn{2}{c}{DAG} & \multicolumn{2}{c}{XLinear} & \multicolumn{2}{c}{CrossLinear} & \multicolumn{2}{c}{TimeXer} & \multicolumn{2}{c}{TiDE} & \multicolumn{2}{c}{xPatch} & \multicolumn{2}{c}{Amplifier} & \multicolumn{2}{c}{PatchTST} & \multicolumn{2}{c}{DLinear}\\
  \cmidrule(lr){3-4}\cmidrule(lr){5-6}\cmidrule(lr){7-8}\cmidrule(lr){9-10}\cmidrule(lr){11-12}\cmidrule(lr){13-14}\cmidrule(lr){15-16}\cmidrule(lr){17-18}\cmidrule(lr){19-20}\cmidrule(lr){21-22}
  \multicolumn{2}{c}{Metrics} & MSE & MAE & MSE & MAE & MSE & MAE & MSE & MAE & MSE & MAE & MSE & MAE & MSE & MAE & MSE & MAE & MSE & MAE & MSE & MAE\\
  \midrule
  \multirow{3}{*}[1.807pt]{\fullresdatasetlabel{NP}} & 24 & 0.228 & 0.280 & \textbf{\textcolor{red}{0.202}} & \textbf{\textcolor{red}{0.237}} & 0.244 & 0.285 & \textcolor{blue}{0.210} & \textcolor{blue}{0.266} & 0.236 & \textcolor{blue}{0.266} & 0.284 & 0.301 & 0.234 & 0.278 & 0.252 & 0.303 & 0.249 & 0.294 & 0.282 & 0.337\\
   & 360 & \textbf{\textcolor{red}{0.473}} & \textbf{\textcolor{red}{0.440}} & \textcolor{blue}{0.521} & \textcolor{blue}{0.451} & 0.531 & 0.490 & 0.531 & 0.508 & 0.600 & 0.475 & 0.601 & 0.498 & 0.523 & 0.461 & 0.587 & 0.534 & 0.530 & 0.498 & 0.601 & 0.552\\
  \cmidrule(l{0pt}r{0pt}){2-22}
   & Avg & \textbf{\textcolor{red}{0.350}} & \textcolor{blue}{0.360} & \textcolor{blue}{0.362} & \textbf{\textcolor{red}{0.344}} & 0.388 & 0.387 & 0.371 & 0.387 & 0.418 & 0.371 & 0.443 & 0.400 & 0.379 & 0.370 & 0.420 & 0.419 & 0.390 & 0.396 & 0.442 & 0.445\\
  \midrule
  \multirow{3}{*}[1.506pt]{\fullresdatasetlabel{PJM}} & 24 & \textcolor{blue}{0.061} & \textcolor{blue}{0.154} & \textbf{\textcolor{red}{0.057}} & \textbf{\textcolor{red}{0.143}} & 0.093 & 0.197 & 0.088 & 0.191 & 0.075 & 0.166 & 0.106 & 0.214 & 0.077 & 0.168 & 0.096 & 0.208 & 0.116 & 0.239 & 0.096 & 0.208\\
   & 360 & \textbf{\textcolor{red}{0.102}} & \textbf{\textcolor{red}{0.198}} & \textcolor{blue}{0.130} & \textcolor{blue}{0.218} & 0.158 & 0.275 & 0.135 & 0.254 & 0.140 & 0.231 & 0.177 & 0.279 & 0.131 & 0.220 & 0.177 & 0.285 & 0.149 & 0.279 & 0.164 & 0.278\\
  \cmidrule(l{0pt}r{0pt}){2-22}
   & Avg & \textbf{\textcolor{red}{0.081}} & \textbf{\textcolor{red}{0.176}} & \textcolor{blue}{0.094} & \textcolor{blue}{0.181} & 0.126 & 0.236 & 0.112 & 0.223 & 0.108 & 0.199 & 0.142 & 0.247 & 0.104 & 0.194 & 0.137 & 0.247 & 0.133 & 0.259 & 0.130 & 0.243\\
  \midrule
  \multirow{3}{*}[1.506pt]{\fullresdatasetlabel{BE}} & 24 & \textbf{\textcolor{red}{0.353}} & \textcolor{blue}{0.242} & \textcolor{blue}{0.361} & \textbf{\textcolor{red}{0.229}} & 0.421 & 0.268 & 0.391 & 0.259 & 0.392 & 0.253 & 0.426 & 0.285 & 0.411 & 0.256 & 0.471 & 0.339 & 0.452 & 0.326 & 0.451 & 0.310\\
   & 360 & \textcolor{blue}{0.492} & \textbf{\textcolor{red}{0.307}} & \textbf{\textcolor{red}{0.485}} & 0.330 & 0.609 & 0.456 & 0.568 & 0.416 & 0.512 & \textcolor{blue}{0.327} & 0.571 & 0.364 & 0.579 & 0.410 & 0.646 & 0.487 & 0.702 & 0.538 & 0.600 & 0.442\\
  \cmidrule(l{0pt}r{0pt}){2-22}
   & Avg & \textbf{\textcolor{red}{0.422}} & \textbf{\textcolor{red}{0.274}} & \textcolor{blue}{0.423} & \textcolor{blue}{0.280} & 0.515 & 0.362 & 0.480 & 0.338 & 0.452 & 0.290 & 0.499 & 0.325 & 0.495 & 0.333 & 0.559 & 0.413 & 0.577 & 0.432 & 0.526 & 0.376\\
  \midrule
  \multirow{3}{*}[1.581pt]{\fullresdatasetlabel{FR}} & 24 & \textbf{\textcolor{red}{0.337}} & \textcolor{blue}{0.193} & \textcolor{blue}{0.355} & \textbf{\textcolor{red}{0.171}} & 0.404 & 0.241 & 0.390 & 0.226 & 0.366 & 0.208 & 0.418 & 0.255 & 0.424 & 0.235 & 0.459 & 0.348 & 0.518 & 0.368 & 0.422 & 0.265\\
   & 360 & 0.491 & 0.281 & \textbf{\textcolor{red}{0.473}} & \textbf{\textcolor{red}{0.268}} & 0.599 & 0.390 & 0.575 & 0.370 & \textcolor{blue}{0.489} & \textcolor{blue}{0.273} & 0.551 & 0.308 & 0.556 & 0.350 & 0.648 & 0.468 & 0.658 & 0.452 & 0.572 & 0.362\\
  \cmidrule(l{0pt}r{0pt}){2-22}
   & Avg & \textbf{\textcolor{red}{0.414}} & \textcolor{blue}{0.237} & \textbf{\textcolor{red}{0.414}} & \textbf{\textcolor{red}{0.220}} & 0.502 & 0.316 & 0.483 & 0.298 & \textcolor{blue}{0.428} & 0.241 & 0.485 & 0.282 & 0.490 & 0.293 & 0.554 & 0.408 & 0.588 & 0.410 & 0.497 & 0.314\\
  \midrule
  \multirow{3}{*}[1.280pt]{\fullresdatasetlabel{DE}} & 24 & 0.365 & 0.372 & \textbf{\textcolor{red}{0.277}} & \textbf{\textcolor{red}{0.322}} & 0.397 & 0.406 & 0.387 & 0.396 & \textcolor{blue}{0.339} & \textcolor{blue}{0.362} & 0.367 & 0.383 & 0.399 & 0.394 & 0.394 & 0.407 & 0.413 & 0.412 & 0.423 & 0.426\\
   & 360 & \textcolor{blue}{0.480} & \textcolor{blue}{0.426} & \textbf{\textcolor{red}{0.462}} & \textbf{\textcolor{red}{0.418}} & 0.590 & 0.495 & 0.583 & 0.507 & 0.610 & 0.474 & 0.630 & 0.511 & 0.550 & 0.472 & 0.551 & 0.474 & 0.589 & 0.498 & 0.573 & 0.487\\
  \cmidrule(l{0pt}r{0pt}){2-22}
   & Avg & \textcolor{blue}{0.422} & \textcolor{blue}{0.399} & \textbf{\textcolor{red}{0.370}} & \textbf{\textcolor{red}{0.370}} & 0.493 & 0.451 & 0.485 & 0.452 & 0.475 & 0.418 & 0.499 & 0.447 & 0.475 & 0.433 & 0.473 & 0.441 & 0.501 & 0.455 & 0.498 & 0.457\\
  \midrule
  \multirow{3}{*}[2.484pt]{\fullresdatasetlabel{Energy}} & 24 & \textbf{\textcolor{red}{0.076}} & \textcolor{blue}{0.217} & \textcolor{blue}{0.079} & \textbf{\textcolor{red}{0.215}} & 0.178 & 0.339 & 0.241 & 0.418 & 0.122 & 0.273 & 0.103 & 0.248 & 0.092 & 0.240 & 0.138 & 0.306 & 0.239 & 0.390 & 0.085 & 0.230\\
   & 360 & \textbf{\textcolor{red}{0.133}} & \textbf{\textcolor{red}{0.292}} & \textcolor{blue}{0.169} & \textcolor{blue}{0.320} & 0.572 & 0.638 & 0.237 & 0.385 & 0.204 & 0.357 & 0.202 & 0.355 & 0.204 & 0.367 & 0.328 & 0.472 & 0.214 & 0.363 & 0.263 & 0.416\\
  \cmidrule(l{0pt}r{0pt}){2-22}
   & Avg & \textbf{\textcolor{red}{0.105}} & \textbf{\textcolor{red}{0.255}} & \textcolor{blue}{0.124} & \textcolor{blue}{0.268} & 0.375 & 0.489 & 0.239 & 0.402 & 0.163 & 0.315 & 0.153 & 0.302 & 0.148 & 0.304 & 0.233 & 0.389 & 0.227 & 0.377 & 0.174 & 0.323\\
  \midrule
  \multirow{3}{*}[\dimexpr0.8ex-0.075pt\relax]{\fullresdatasetlabel{Sdwpfm1}} & 24 & \textbf{\textcolor{red}{0.304}} & \textbf{\textcolor{red}{0.371}} & 0.351 & \textcolor{blue}{0.400} & \textcolor{blue}{0.319} & 0.411 & 0.355 & 0.473 & 0.558 & 0.533 & 0.474 & 0.488 & 0.669 & 0.580 & 0.364 & 0.445 & 0.374 & 0.454 & 0.417 & 0.501\\
   & 360 & \textbf{\textcolor{red}{0.290}} & \textbf{\textcolor{red}{0.361}} & 0.495 & 0.522 & \textcolor{blue}{0.382} & \textcolor{blue}{0.459} & 0.497 & 0.532 & 0.845 & 0.684 & 0.492 & 0.526 & 0.592 & 0.556 & 0.510 & 0.535 & 0.497 & 0.550 & 0.480 & 0.562\\
  \cmidrule(l{0pt}r{0pt}){2-22}
   & Avg & \textbf{\textcolor{red}{0.297}} & \textbf{\textcolor{red}{0.366}} & 0.423 & 0.461 & \textcolor{blue}{0.351} & \textcolor{blue}{0.435} & 0.426 & 0.503 & 0.702 & 0.609 & 0.483 & 0.507 & 0.631 & 0.568 & 0.437 & 0.490 & 0.436 & 0.502 & 0.449 & 0.532\\
  \midrule
  \multirow{3}{*}[\dimexpr0.8ex-0.527pt\relax]{\fullresdatasetlabel{Sdwpfm2}} & 24 & \textbf{\textcolor{red}{0.363}} & \textbf{\textcolor{red}{0.397}} & \textcolor{blue}{0.372} & \textcolor{blue}{0.414} & 0.458 & 0.530 & 0.477 & 0.536 & 0.627 & 0.570 & 0.461 & 0.492 & 0.508 & 0.478 & 0.394 & 0.462 & 0.418 & 0.492 & 0.459 & 0.530\\
   & 360 & \textbf{\textcolor{red}{0.348}} & \textbf{\textcolor{red}{0.397}} & 0.583 & 0.556 & \textcolor{blue}{0.439} & 0.518 & 0.589 & 0.611 & 0.978 & 0.736 & 0.511 & 0.540 & 0.523 & \textcolor{blue}{0.513} & 0.587 & 0.563 & 0.602 & 0.603 & 0.589 & 0.630\\
  \cmidrule(l{0pt}r{0pt}){2-22}
   & Avg & \textbf{\textcolor{red}{0.355}} & \textbf{\textcolor{red}{0.397}} & 0.478 & \textcolor{blue}{0.485} & \textcolor{blue}{0.449} & 0.524 & 0.533 & 0.574 & 0.803 & 0.653 & 0.486 & 0.516 & 0.516 & 0.496 & 0.491 & 0.513 & 0.510 & 0.548 & 0.524 & 0.580\\
  \midrule
  \multirow{3}{*}[\dimexpr0.8ex-0.226pt\relax]{\fullresdatasetlabel{Sdwpfh1}} & 24 & \textbf{\textcolor{red}{0.287}} & \textbf{\textcolor{red}{0.356}} & \textcolor{blue}{0.408} & \textcolor{blue}{0.438} & 0.501 & 0.577 & 0.548 & 0.585 & 0.651 & 0.587 & 0.434 & 0.489 & 0.524 & 0.505 & 0.576 & 0.627 & 0.422 & 0.505 & 0.557 & 0.613\\
   & 360 & \textbf{\textcolor{red}{0.284}} & \textbf{\textcolor{red}{0.351}} & 0.489 & 0.534 & 0.479 & 0.554 & 0.566 & 0.601 & 0.841 & 0.700 & \textcolor{blue}{0.472} & 0.527 & \textcolor{blue}{0.472} & \textcolor{blue}{0.504} & 0.497 & 0.569 & 0.513 & 0.548 & 0.600 & 0.635\\
  \cmidrule(l{0pt}r{0pt}){2-22}
   & Avg & \textbf{\textcolor{red}{0.285}} & \textbf{\textcolor{red}{0.353}} & \textcolor{blue}{0.449} & \textcolor{blue}{0.486} & 0.490 & 0.566 & 0.557 & 0.593 & 0.746 & 0.644 & 0.453 & 0.508 & 0.498 & 0.505 & 0.537 & 0.598 & 0.468 & 0.527 & 0.579 & 0.624\\
  \midrule
  \multirow{3}{*}[\dimexpr0.8ex-0.376pt\relax]{\fullresdatasetlabel{Sdwpfh2}} & 24 & \textbf{\textcolor{red}{0.325}} & \textbf{\textcolor{red}{0.383}} & 0.438 & \textcolor{blue}{0.465} & \textcolor{blue}{0.403} & 0.474 & 0.468 & 0.540 & 0.820 & 0.677 & 0.579 & 0.553 & 0.640 & 0.554 & 0.473 & 0.533 & 0.457 & 0.527 & 0.633 & 0.653\\
   & 360 & \textbf{\textcolor{red}{0.327}} & \textbf{\textcolor{red}{0.378}} & 0.608 & 0.595 & \textcolor{blue}{0.406} & \textcolor{blue}{0.486} & 0.608 & 0.609 & 0.962 & 0.761 & 0.619 & 0.614 & 0.579 & 0.547 & 0.569 & 0.628 & 0.641 & 0.632 & 0.704 & 0.674\\
  \cmidrule(l{0pt}r{0pt}){2-22}
   & Avg & \textbf{\textcolor{red}{0.326}} & \textbf{\textcolor{red}{0.381}} & 0.523 & 0.530 & \textcolor{blue}{0.405} & \textcolor{blue}{0.480} & 0.538 & 0.575 & 0.891 & 0.719 & 0.599 & 0.584 & 0.610 & 0.551 & 0.521 & 0.581 & 0.549 & 0.580 & 0.669 & 0.664\\
  \midrule
  \multirow{3}{*}[1.430pt]{\fullresdatasetlabel{Colbun}} & 10 & \textbf{\textcolor{red}{0.046}} & \textcolor{blue}{0.095} & 0.061 & \textbf{\textcolor{red}{0.094}} & \textcolor{blue}{0.053} & 0.103 & 0.071 & 0.102 & 0.113 & 0.172 & 0.089 & 0.131 & 0.090 & 0.104 & 0.071 & 0.121 & 0.062 & 0.122 & 0.069 & 0.151\\
   & 30 & \textcolor{blue}{0.139} & \textbf{\textcolor{red}{0.201}} & \textbf{\textcolor{red}{0.135}} & \textcolor{blue}{0.215} & 0.192 & 0.303 & 0.182 & 0.288 & 0.176 & 0.299 & 0.240 & 0.322 & 0.217 & 0.315 & 0.275 & 0.370 & 0.417 & 0.496 & 0.245 & 0.285\\
  \cmidrule(l{0pt}r{0pt}){2-22}
   & Avg & \textbf{\textcolor{red}{0.092}} & \textbf{\textcolor{red}{0.148}} & \textcolor{blue}{0.098} & \textcolor{blue}{0.155} & 0.122 & 0.203 & 0.127 & 0.195 & 0.145 & 0.236 & 0.165 & 0.227 & 0.154 & 0.210 & 0.173 & 0.246 & 0.240 & 0.309 & 0.157 & 0.218\\
  \midrule
  \multirow{3}{*}[2.334pt]{\fullresdatasetlabel{Rapel}} & 10 & \textcolor{blue}{0.153} & \textcolor{blue}{0.205} & \textbf{\textcolor{red}{0.151}} & \textbf{\textcolor{red}{0.203}} & 0.162 & 0.210 & 0.163 & 0.209 & 0.301 & 0.308 & 0.228 & 0.271 & 0.161 & 0.216 & 0.181 & 0.227 & 0.163 & 0.218 & 0.184 & 0.239\\
   & 30 & \textcolor{blue}{0.262} & \textbf{\textcolor{red}{0.332}} & 0.309 & 0.408 & \textbf{\textcolor{red}{0.261}} & \textcolor{blue}{0.352} & 0.340 & 0.417 & 0.387 & 0.416 & 0.411 & 0.432 & 0.505 & 0.546 & 0.333 & 0.416 & 0.374 & 0.445 & 0.316 & 0.410\\
  \cmidrule(l{0pt}r{0pt}){2-22}
   & Avg & \textbf{\textcolor{red}{0.208}} & \textbf{\textcolor{red}{0.269}} & 0.230 & 0.306 & \textcolor{blue}{0.212} & \textcolor{blue}{0.281} & 0.252 & 0.313 & 0.344 & 0.362 & 0.320 & 0.352 & 0.333 & 0.381 & 0.257 & 0.322 & 0.269 & 0.332 & 0.250 & 0.325\\
  \midrule
  \multicolumn{2}{c}{\makecell{Overall\\Avg}} & \textbf{\textcolor{red}{0.280}} & \textbf{\textcolor{red}{0.301}} & \textcolor{blue}{0.332} & \textcolor{blue}{0.340} & 0.369 & 0.394 & 0.383 & 0.404 & 0.473 & 0.421 & 0.394 & 0.391 & 0.403 & 0.386 & 0.399 & 0.422 & 0.407 & 0.427 & 0.408 & 0.425\\
  \midrule
  \multicolumn{2}{c}{1\textsuperscript{st} Count} & 26 & 23 & 10 & 13 & 1 & 0 & 0 & 0 & 0 & 0 & 0 & 0 & 0 & 0 & 0 & 0 & 0 & 0 & 0 & 0\\
  \bottomrule
  \end{tabularx}
\end{table*}

\subsection{Experimental setup}

\subsubsection{Datasets and evaluation protocol}
\label{app:datasets}
We use the 12 public TSF-X datasets from the DAG benchmark \parencite{dag2026}: Electricity Price Forecasting (EPF; NP, PJM, BE, FR, DE), energy generation (Energy), wind power (Sdwpfm1/2 and Sdwpfh1/2), and hydropower (Colbun, Rapel). Each task has one target and 2--6 exogenous variables. Electricity-price, energy, and wind datasets use paired lookback/horizon settings $(T,F)=(168,24)$ and $(720,360)$; hydropower datasets use $(60,10)$ and $(180,30)$, yielding 24 tasks. All datasets use chronological 7:1:2 training/validation/test splits. \AppendixRef{app:dataset_details} provides full statistics and variable descriptions.

Following the DAG benchmark, we use future covariates aligned with the prediction window. These include market forecast channels for electricity prices, retrospective European Centre for Medium-Range Weather Forecasts (ECMWF) Reanalysis v5 (ERA5) data for wind power, and benchmark-aligned generation and hydrological covariates. The wind experiments measure prediction given those weather conditions. The day-ahead load case (\SectionRef{sec:province_case}) uses weather forecasts issued before each prediction origin.

\subsubsection{Baselines and future-input adaptation}
\label{app:mlp_fusion}
We compare with nine baselines (\TableRef{tab:main}). TiDE and DAG \parencite{tide2023,dag2026} use future covariates directly, while TimeXer \parencite{timexer2024} uses exogenous tokens for TSF-X. XLinear, CrossLinear, xPatch, Amplifier, PatchTST, and DLinear \parencite{xlinear2026,crosslinear2025,xpatch2025,amplifier2025,patchtst2023,dlinear2023} use the DAG-style MLP-fusion adaptation. All methods receive the same prediction-window covariates. Applicable baselines additionally use historical exogenous inputs, whereas FuExoMLP uses $X^{endo}$ and $Y^{exo}$.

For adapted baselines, the backbone first produces
\begin{equation}
  \hat{Y}^{\mathrm{hist}}=\mathcal{F}_{\mathrm{Model}}\left(X^{endo},X^{exo}\right),\quad \hat{Y}^{\mathrm{hist}}\in\mathbb{R}^{N\times F}.
\end{equation}
The future covariates are then fused with this forecast:
\begin{equation}
  \hat{Y}^{endo}=\mathrm{MLP}_{\mathrm{fuse}}\left([\hat{Y}^{\mathrm{hist}};Y^{exo}]\right).
\end{equation}
The fusion module is a two-layer ReLU MLP with the hidden width specified for each adapted baseline.

\subsubsection{Implementation details}
Experiments use the Time Series Forecasting Benchmark (TFB) \parencite{tfb2024} and the TFB/TSFM-Bench \parencite{tsfmbench2025} rolling evaluation protocol, retaining incomplete final batches during testing. Targets and predictions are standardized using training-set target statistics, and MSE and MAE are averaged over rolling test windows (lower is better). For the main comparison, we run FuExoMLP and XLinear; remaining baselines come from the \href{https://decisionintelligence.github.io/OpenTS/leaderboards/\#covariate_forecasting}{public covariate-forecasting leaderboard} linked by DAG \parencite{dag2026}.

FuExoMLP uses PyTorch 2.4.1 with CUDA 12.1 on one RTX 4090 GPU per run. Training uses Adam and L1 loss, with GELU MLPs, task-specific widths and dropout, learning rates of $10^{-3}$ or $10^{-4}$, at most 50 epochs, early-stopping patience of 5, and a default batch size of 64.

For each dataset--horizon task, we select bounded FuExoMLP settings in stages: fusion weights $\alpha,\rho\in[0,1]$ and discrete recent-state windows $L_s$ within the available history, with $L_s=0$ omitting state conditioning. These configurations remain fixed throughout evaluation and are reused across all controlled comparisons without additional tuning \AppendixRefParen{app:local_global_details}.

\subsection{Forecasting performance}
\label{sec:main_results}
\label{app:complete_results}
When averaging errors over both horizons, FuExoMLP achieves the lowest MSE on 11 of 12 datasets, including a tie with DAG on FR, and the lowest MAE on 9 (\TableRef{tab:main}). Overall, it attains the lowest mean MSE/MAE (0.280/0.301), reducing MSE/MAE by 15.7\%/11.5\% relative to DAG and by 24.1\%/23.6\% relative to XLinear.

FuExoMLP outperforms DAG on both metrics across all eight wind-power tasks, which account for most of the overall improvement (all eight set $L_s=0$, and six also set $\alpha=0$; \AppendixRef{app:local_global_details}). Across the remaining 16 tasks, mean MSE and MAE decrease by 0.85\% and 0.17\% relative to DAG \AppendixRefParen{app:task_regime_details}: FuExoMLP achieves lower two-horizon averages on both metrics for PJM, BE, Energy, Colbun, and Rapel, whereas DAG leads on both metrics in six individual tasks (NP-24, PJM-24, FR-360, DE-24, DE-360, and Rapel-10). These gains across domains and long horizons show the value of decoupling endogenous trajectory projection from shared horizon-local future mapping with optional recent-state conditioning. Since wind benchmarks use retrospective reanalysis, \SectionRef{sec:province_case} tests day-ahead load forecasting with weather forecasts issued before each prediction origin.

Across the 24 tasks, FuExoMLP also achieves the lowest average MSE/MAE ranks, 1.50/1.63. Three independent runs with different random seeds yield lower mean MSE/MAE than DAG (0.294/0.311 vs.\ 0.349/0.352), with smaller average within-task standard deviations; \AppendixRef{app:consistency} provides complete rankings, paired tests, and repeated-run results.

\label{app:results}

\subsection{Efficiency and province-level load forecasting}
\label{sec:efficiency_case}

\subsubsection{Theoretical computational complexity}
\label{sec:computational_complexity}
\TableRef{tab:complexity} compares per-sample forward complexity for a single target with network widths, depths, state-summary width, and calendar dimensions fixed. By contrast, DAG and TimeXer scale quadratically with patch count $M$ (and DAG also with $D^2$), TiDE incurs a bilinear $O(TF)$ term, and CrossLinear, TimeXer, and TiDE all include $O(DT)$. Avoiding quadratic attention and historical exogenous encoding, FuExoMLP encodes history and recent state once and applies shared horizon-local mapping to future inputs, yielding linear scaling $O(T+FD)$.

\begin{table}[pos=tp]
\rmfamily\footnotesize
\centering
\caption{Per-sample forward computational complexity for a single target, with network widths and depths fixed. $T$, $F$, $D$, and $M=\lceil T/p\rceil$ denote lookback length, horizon length, exogenous dimension, and patch count, respectively; $p$ is the patch length.}
\label{tab:complexity}
\footnotesize
\setlength{\tabcolsep}{6pt}
\renewcommand{\arraystretch}{1.12}
\def\tblstrut{\rule[-0.55ex]{0pt}{2.0ex}}
\begin{tabular}{@{}cc@{}}
\toprule
\tblstrut Model & Complexity\\
\midrule
\tblstrut FuExoMLP & $O(T+FD)$\\
\tblstrut DAG & $O(D(M^2+MF)+D^2)$\\
\tblstrut CrossLinear (adapted) & $O(D(T+F))$\\
\tblstrut TimeXer & $O(D(T+F)+M^2+MF)$\\
\tblstrut TiDE & $O(D(T+F)+TF)$\\
\bottomrule
\end{tabular}
\end{table}

\subsubsection{Empirical efficiency and province-level case}
\label{sec:empirical_efficiency}
\label{sec:province_case}
\begin{figure}[width=\columnwidth,pos=tp]
\rmfamily
\centering
\includegraphics[width=\linewidth]{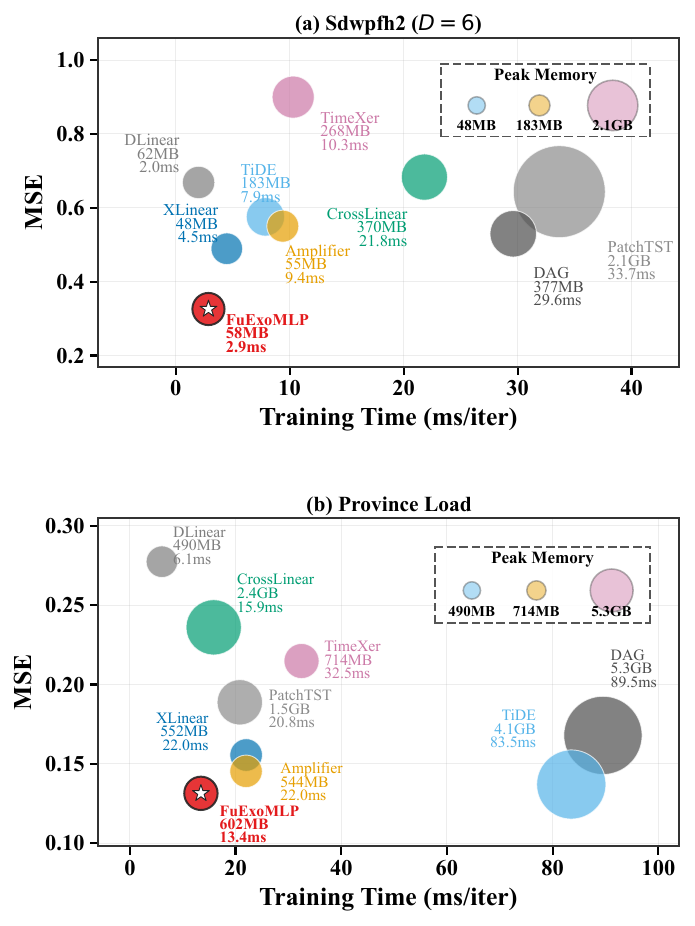}
\caption{Accuracy--time--memory comparison on Sdwpfh2 ($D=6$) and the province-level load case. Sdwpfh2 results are from separate profiling runs with model-specific training schedules, averaged over two horizons. Bubble size denotes peak GPU memory; province batch sizes are listed in \AppendixRef{app:province_protocol}.}
\label{fig:efficiency}
\end{figure}

We evaluate Sdwpfh2 ($D=6$) and an industry partner's province-level day-ahead load case on the same hardware under fixed profiling settings (\FigureRef{fig:efficiency}). The province case uses seven days of 15-minute grid load (672 steps) to forecast the next day (96 steps). For each prediction origin, models use the latest operational forecasts issued beforehand by the Global Forecast System (GFS), Icosahedral Nonhydrostatic (ICON), and ECMWF Integrated Forecasting System (IFS); averaging matching attributes across 46 locations and sources aggregates 782 raw fields into 17 shared weather channels (\AppendixRef{app:province_protocol}). FuExoMLP and DAG both use a batch size of 64. Confidentiality restrictions prevent us from sharing the provincial load data.

On Sdwpfh2 ($D=6$, \FigureRef[(a)]{fig:efficiency}), FuExoMLP achieves the lowest MSE at 2.9~ms per iteration and 58~MB peak GPU memory, cutting step time to roughly $1/10$ and memory to $1/6.5$ of DAG's (29.6~ms, 377~MB). In the provincial load case (\FigureRef[(b)]{fig:efficiency}), FuExoMLP reduces test MSE by 21.7\% relative to DAG (0.131 vs.\ 0.168). Training time per step falls from 89.5~ms to 13.4~ms and peak GPU memory from 5,456~MB (5.3~GB) to 602~MB, reductions of 85.0\% and 89.0\%, respectively. The ratio of DAG's peak GPU memory to FuExoMLP's is 6.5 on Sdwpfh2 and 9.1 in the provincial load case ($T=672$, $D=17$). FuExoMLP also outperforms TimeXer and CrossLinear in MSE, step time, and memory under their reported configurations.

\subsection{Controlled Local--Global comparisons}
\label{sec:local_global}
We test the value of cross-step future-exogenous mixing on the 24 dataset--horizon tasks. Local is FuExoMLP. Global-P maps the full future-condition window jointly to the trajectory, with approximately matched future-mapper parameters. Global-C supplies full-window conditions to a step-wise mapper and additionally closely matches forward Floating-Point Operations (FLOPs). Both controls retain the ETP and state-encoder architectures, covariates, time features, fusion, training procedure, and selected task configurations; only the future mapper changes.

\TableRef{tab:local_global} shows that Local achieves lower MSE and MAE on 20/24 tasks against Global-P and 22/24 against Global-C, including all ten $F=360$ tasks under both comparisons. Local also achieves lower MSE and MAE than Global-C on 14 of the 16 non-wind tasks, reducing their mean MSE by 21.1\% (0.262 vs.\ 0.332). For Global-C, mean future-mapper parameters and total forward FLOPs differ from Local by 0.055\% and 0.159\%, respectively. Both Global controls improve MSE on PJM-24 and Colbun-30; Global-C reduces Colbun-30 MSE by 30.5\%.

To examine when other horizon steps add predictive value, we fit Ridge probes with the same recent-target history and either same-step or full-window future covariates and time features. We define cross-horizon improvement (CHI) as
\begin{equation}
\mathrm{CHI}=
\frac{\mathrm{MSE}_{\mathrm{local\ probe}}-
      \mathrm{MSE}_{\mathrm{global\ probe}}}
     {\mathrm{MSE}_{\mathrm{local\ probe}}}.
\label{eq:chi}
\end{equation}
Across the 24 tasks, CHI correlates with the relative MSE reduction of Global-P/Global-C over Local (Spearman $\rho_s=0.789/0.655$). Colbun-30 and PJM-24 combine positive CHI with Global gains, whereas Colbun-10 has CHI $=0.347$ but favors Local. \AppendixRef{app:local_global_details} provides configurations, probe protocols, and task-wise results.

\begin{table}[pos=tp]
\rmfamily\footnotesize
\centering
\caption{Local--Global comparisons over 24 tasks. P matches future-mapper parameters; C also matches per-sample forward computation. Params and FLOPs are task means; FLOPs count twice the linear-layer multiply--accumulates. For each control, Local wins on the same tasks under both metrics.}
\label{tab:local_global}
\footnotesize
\setlength{\tabcolsep}{3pt}
\renewcommand{\arraystretch}{1.12}
\begin{tabularx}{\columnwidth}{@{}P{0.25\columnwidth}YYY@{}}
\toprule
Mapper & Local & Global-P & Global-C\\
\midrule
Params (K) & 540.285 & 539.555 & 540.582\\
FLOPs (M) & 57.960 & 4.498 & 57.867\\
\midrule
MSE $\downarrow$ & \textbf{0.280} & 0.420 & 0.369\\
MAE $\downarrow$ & \textbf{0.301} & 0.397 & 0.375\\
\midrule
Local wins & -- & 20/24 & 22/24\\
\bottomrule
\end{tabularx}
\end{table}

\subsection{State--exogenous interaction}
\label{sec:state_interaction}
We evaluate state-dependent exogenous responses and their predictive value. For fixed future-time features $\Phi_t$, let $q(s,e;\Phi_t)$ denote the candidate in Eq.~\eqref{eq:future_fusion}, with aligned exogenous input $e$. The four-point response
\begin{equation}
\begin{aligned}
I_t^{q}={}&q(s_1,e_1;\Phi_t)-q(s_1,e_0;\Phi_t)\\
         &-q(s_0,e_1;\Phi_t)+q(s_0,e_0;\Phi_t),
\end{aligned}
\label{eq:state_interaction}
\end{equation}
compares the same exogenous change under two recent states. Additive mappings $a(s,\Phi_t)+b(e,\Phi_t)$ have $I_t^q=0$. Holding ETP fixed gives the final response $I_t=(1-\alpha)I_t^q$, a post-training diagnostic in training-target standard-deviation units.

Full is FuExoMLP. Additive-State Local retains the same inputs, ETP and state-encoder architectures, fusion settings, training procedure, and initial ETP/state-encoder weights, while constraining the future-condition candidate to
\begin{equation}
\begin{aligned}
q_{\mathrm{add}}(s,e;\Phi_t)
={}&(1-\rho)\big[a_0(s)+b_0(e)\big]\\
&+\rho\big[a_1(s,\Phi_t)+b_1(e,\Phi_t)\big].
\end{aligned}
\label{eq:additive_control}
\end{equation}
Their active future-mapper parameter counts differ by less than 0.4\%. On the original rolling test windows, Full obtains lower MSE and MAE on all six evaluated state-enabled tasks (\TableRef{tab:state_interaction}). Relative to Additive, mean MSE and MAE on these six tasks drop by 15.1\% and 9.0\% (from unrounded errors). As a sanity check, both state-free controls ($L_s=0$) reduce to the same network and yield identical forecasts.

For the frozen-model analysis, we pair two observed states with a shared exogenous perturbation while holding ETP history and output, calendar features, other future steps, normalization, and fusion weights fixed. Earlier test windows supply donors screened by predefined calendar and input-matching rules, yielding accepted comparisons for 5.5\%--91.0\% of attempted origin--position pairs. Full exhibits nonzero responses on all six state-enabled tasks, whereas both state-free controls remain identically zero. \AppendixRef{app:state_diagnostics} provides control settings, the pairing protocol, full response statistics, numerical checks, and state-mismatch results.

\begin{table*}[width=\textwidth,pos=tp]
\rmfamily\footnotesize
\centering
\caption{State-interaction controls. Full is FuExoMLP; Additive is Additive-State Local. The mean covers the six evaluated state-enabled tasks, and the final two are state-free controls ($L_s=0$). MSE/MAE use original rolling test windows. Median $|I_t|$ reports Full's final-response magnitude on the listed matched pairs, in training-target standard-deviation units.}
\label{tab:state_interaction}
\footnotesize
\setlength{\tabcolsep}{4pt}
\renewcommand{\arraystretch}{1.18}
\rmfamily\fontsize{8pt}{10pt}\selectfont
\setlength{\aboverulesep}{0.4pt}
\setlength{\belowrulesep}{1.6pt}
\begin{tabular*}{\textwidth}{@{\extracolsep{\fill}}lrrrrrrr@{}}
\toprule
\multirow{2}{*}{Task} & \multirow{2}{*}{$L_s$} &
\multicolumn{2}{c}{Full} & \multicolumn{2}{c}{Additive} &
\multirow{2}{*}{Median $|I_t|$} & \multirow{2}{*}{Pairs}\\
\cmidrule(lr){3-4}\cmidrule(lr){5-6}
& & MSE & MAE & MSE & MAE & & \\
\midrule
Colbun-10 & 60 & \textbf{0.046} & \textbf{0.095} & 0.054 & 0.099 & 0.0073 & 704\\
Colbun-30 & 60 & \textbf{0.139} & \textbf{0.201} & 0.172 & 0.222 & 0.0556 & 589\\
PJM-24 & 24 & \textbf{0.061} & \textbf{0.154} & 0.063 & 0.156 & 0.0150 & 1397\\
Energy-24 & 96 & \textbf{0.076} & \textbf{0.217} & 0.100 & 0.251 & 0.0214 & 180\\
Energy-360 & 90 & \textbf{0.133} & \textbf{0.292} & 0.155 & 0.319 & 0.0092 & 85\\
NP-24 & 34 & \textbf{0.228} & \textbf{0.280} & 0.261 & 0.314 & 0.0407 & 1232\\
\midrule
Mean & -- & \textbf{0.114} & \textbf{0.206} & 0.134 & 0.227 & -- & --\\
\midrule
Sdwpfh2-24 & 0 & \textbf{0.325} & \textbf{0.383} & \textbf{0.325} & \textbf{0.383} & 0.0000 & 1147\\
Sdwpfh1-24 & 0 & \textbf{0.287} & \textbf{0.356} & \textbf{0.287} & \textbf{0.356} & 0.0000 & 1149\\
\bottomrule
\end{tabular*}
\end{table*}

\begin{table*}[width=\textwidth,pos=tp]
\rmfamily\footnotesize
\centering
\caption{Ablations and structural controls. Each dataset score averages two horizons before rounding, so values may differ by 0.001 from \TableRef{tab:main}'s rounded-row means. Inactive components leave the score unchanged. WindowConcat and FullHist denote WindowConcatMLP and FullHist-State. Bold marks the lowest displayed error in each column.}
\label{tab:ablation}
\footnotesize
\setlength{\tabcolsep}{0pt}
\renewcommand{\arraystretch}{1.12}
\def\tblsep{\hspace{5.95pt}}
\def\tblstrut{\rule[-0.55ex]{0pt}{2.0ex}}
\def\tblpair#1#2{\makebox[0.5\linewidth][c]{#1}\makebox[0.5\linewidth][c]{#2}}
\def\tblmodel#1{\makebox[\linewidth][c]{\footnotesize #1}}
\def\tbltoprule{\noalign{\hrule height 0.60pt}}
\def\tblmidrule{\noalign{\hrule height 0.35pt}}
\def\tblbottomrule{\noalign{\hrule height 0.60pt}}
\begin{tabularx}{\textwidth}{@{}Q{0.155\textwidth}@{\tblsep}*{4}{Y@{\tblsep}}Y@{}}
\tbltoprule
\tblstrut Models & \tblmodel{PJM} & \tblmodel{Energy} & \tblmodel{Sdwpfh1} & \tblmodel{Colbun} & \tblmodel{Average}\\
\tblmidrule
\tblstrut Metrics & \tblpair{MSE}{MAE} & \tblpair{MSE}{MAE} & \tblpair{MSE}{MAE} & \tblpair{MSE}{MAE} & \tblpair{MSE}{MAE}\\
\tblmidrule
\tblstrut w/o SCFM\&\allowbreak SFTA & \tblpair{0.136}{0.224} & \tblpair{0.177}{0.322} & \tblpair{0.770}{0.655} & \tblpair{0.156}{0.197} & \tblpair{0.310}{0.349}\\
\tblstrut w/o ETP & \tblpair{0.086}{0.184} & \tblpair{0.135}{0.292} & \tblpair{0.307}{0.362} & \tblpair{0.100}{0.155} & \tblpair{0.157}{0.248}\\
\tblmidrule
\tblstrut Exog-only & \tblpair{0.150}{0.267} & \tblpair{0.786}{0.773} & \tblpair{0.307}{0.362} & \tblpair{0.727}{0.680} & \tblpair{0.493}{0.521}\\
\tblstrut w/o State\&SFTA & \tblpair{0.109}{0.205} & \tblpair{0.170}{0.329} & \tblpair{\textbf{0.286}}{\textbf{0.353}} & \tblpair{0.481}{0.488} & \tblpair{0.262}{0.344}\\
\tblstrut WindowConcat & \tblpair{0.100}{0.183} & \tblpair{0.236}{0.375} & \tblpair{0.518}{0.551} & \tblpair{0.125}{0.239} & \tblpair{0.245}{0.337}\\
\tblmidrule
\tblstrut w/o State & \tblpair{0.084}{0.182} & \tblpair{0.114}{0.270} & \tblpair{\textbf{0.286}}{\textbf{0.353}} & \tblpair{0.481}{0.488} & \tblpair{0.241}{0.323}\\
\tblstrut FullHist & \tblpair{0.091}{0.183} & \tblpair{0.109}{0.262} & \tblpair{0.436}{0.427} & \tblpair{0.178}{0.228} & \tblpair{0.203}{0.275}\\
\tblmidrule
\tblstrut w/o SFTA & \tblpair{0.096}{0.192} & \tblpair{0.110}{0.258} & \tblpair{\textbf{0.286}}{\textbf{0.353}} & \tblpair{\textbf{0.092}}{\textbf{0.148}} & \tblpair{0.146}{0.238}\\
\tblstrut w/o Base-SCFM & \tblpair{\textbf{0.082}}{\textbf{0.176}} & \tblpair{0.105}{0.256} & \tblpair{0.410}{0.450} & \tblpair{0.144}{0.188} & \tblpair{0.185}{0.268}\\
\tblmidrule
\tblstrut FuExoMLP & \tblpair{\textbf{0.082}}{\textbf{0.176}} & \tblpair{\textbf{0.104}}{\textbf{0.254}} & \tblpair{\textbf{0.286}}{\textbf{0.353}} & \tblpair{\textbf{0.092}}{\textbf{0.148}} & \tblpair{\textbf{0.141}}{\textbf{0.233}}\\
\tblbottomrule
\end{tabularx}
\end{table*}

\subsection{Ablation study}
\label{sec:input_design}

\TableRef{tab:ablation} compares FuExoMLP with seven ablations and two structural controls on four datasets. Setting $\alpha=1$ retains ETP alone (w/o SCFM\&SFTA), whereas $\alpha=0$ removes ETP while keeping the remaining future-branch settings (w/o ETP). Disabling ETP, state conditioning, and SFTA ($\alpha=L_s=\rho=0$) leaves only the aligned-step future mapper (Exog-only); on Sdwpfh1 ($L_s=\rho=0$), Exog-only and w/o ETP coincide, and at $F=360$ ($\alpha=0$) both match FuExoMLP. Within the future branch, fixing $\alpha$ and setting $L_s=\rho=0$, $L_s=0$, $\rho=0$, or $\rho=1$ yields w/o State\&SFTA, w/o State, w/o SFTA, and w/o Base-SCFM, respectively. Each distinct ablation is retrained with all remaining hyperparameters fixed; inactive ablations reuse the full model's predictions.

Two structural controls modify the decoupled pathway itself: WindowConcatMLP feeds flattened target history, future covariates, and time encodings into a single MLP, whereas FullHist-State replaces the compact state window $L_s$ with the full target history $T$.

FuExoMLP achieves the lowest mean MSE and MAE (0.141/0.233), versus WindowConcatMLP (0.245/0.337), FullHist-State (0.203/0.275), and Exog-only (0.493/0.521), showing that decoupling historical projection from horizon-local mapping outperforms single-MLP concatenation and that a compact state window is more effective than the full target history. Across the six state-enabled tasks (PJM, Energy, and Colbun), recent-state conditioning lowers both errors on five tasks (removing it raises Colbun MSE from 0.092 to 0.481), confirming its role in modeling state-dependent exogenous responses. Across the four tasks with $\rho>0$ (PJM and Energy), SFTA lowers mean MSE/MAE from 0.103/0.225 to 0.093/0.215 (improving three tasks with a slight rise on Energy-24), whereas forcing SFTA alone (w/o Base-SCFM) degrades average MSE/MAE to 0.185/0.268; keeping SFTA as a selectable candidate thus captures useful calendar structure without hurting calendar-insensitive tasks. \AppendixRef{app:input_checks} reports further input diagnostics.

\subsection{Generality as a future-exogenous adapter}
\label{sec:adapter_generality}
We test whether the future-condition mapping transfers beyond ETP by pairing SCFM/SFTA as FuExoAdapter with DLinear, PatchTST, Amplifier, and xPatch (\TableRef{tab:adapter_summary}). Each backbone forecast $\hat{Y}^{\mathrm{backbone}}$ replaces ETP in Eq.~\eqref{eq:branch_fusion}, while FuExoAdapter supplies $\hat{Y}^{fut}$ via $\hat{Y}^{endo}=\alpha\hat{Y}^{\mathrm{backbone}}+(1-\alpha)\hat{Y}^{fut}$, reusing FuExoMLP's $\alpha$, $\rho$, and branch settings with no additional per-backbone tuning.

\begingroup
\setlength{\intextsep}{6pt}
\begin{table}[pos=tp]
\rmfamily\footnotesize
\centering
\caption{FuExoAdapter results averaged over eight tasks per backbone (four datasets, two horizons). Ori.: no future-exogenous fusion; +MLP: ordinary MLP fusion; +Adapter: FuExoAdapter. Lower is better.}
\label{tab:adapter_summary}
\footnotesize
\setlength{\tabcolsep}{0pt}
\def\adaptersep{\hspace{3.25pt}}
\begin{tabular}{@{}Q{0.18\columnwidth}@{\adaptersep}*{2}{Q{0.126\columnwidth}}@{\adaptersep}*{2}{Q{0.126\columnwidth}}@{\adaptersep}*{2}{Q{0.126\columnwidth}}@{}}
\toprule
Models & \multicolumn{2}{c@{\adaptersep}}{Ori.} & \multicolumn{2}{c@{\adaptersep}}{+MLP} & \multicolumn{2}{c}{+Adapter}\\
\midrule
Metrics & MSE & MAE & MSE & MAE & MSE & MAE\\
\midrule
xPatch & 0.313 & 0.339 & 0.226 & 0.303 & \textbf{0.179} & \textbf{0.265}\\
Amplifier & 0.395 & 0.400 & 0.270 & 0.370 & \textbf{0.198} & \textbf{0.296}\\
PatchTST & 0.325 & 0.378 & 0.267 & 0.368 & \textbf{0.194} & \textbf{0.297}\\
DLinear & 0.323 & 0.389 & 0.260 & 0.352 & \textbf{0.202} & \textbf{0.304}\\
\bottomrule
\end{tabular}
\end{table}
\endgroup
The experiment covers PJM, Energy, Sdwpfh1, and Colbun at two horizons each, giving ordinary two-layer MLP fusion and FuExoAdapter identical future covariates.

Across all 32 comparisons, FuExoAdapter lowers mean MSE/MAE from 0.256/0.348 for ordinary MLP fusion to 0.193/0.290, reductions of 24.4\%/16.6\%, improving each metric in 29 of 32 comparisons and both metrics in 28, with lower mean errors for all four backbones (\TableRef{tab:adapter_summary}). To verify gains when every host backbone actively contributes to the fused forecast, restricting to the 24 comparisons with $\alpha>0$ (excluding Sdwpfh1-360 and Colbun-10, where $\alpha=0$) still yields 21/24 MSE wins and 22/24 MAE wins, lowering mean MSE/MAE by 24.8\%/17.3\%. Under identical future covariates and without per-backbone retuning, these gains show that SCFM/SFTA serves as a plug-and-play, state-conditioned horizon-local module across diverse backbones. \AppendixRef{app:fuexoadapter} gives complete horizon-level results.

\subsection{Parameter and lookback analysis}
\label{sec:parameter_analysis}

\begin{figure*}[width=\textwidth,pos=tp]
\rmfamily
  \centering
  \includegraphics[width=\textwidth]{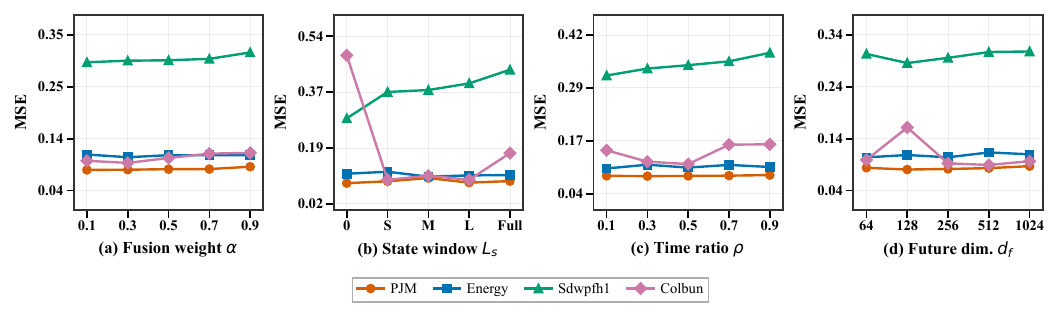}
  \caption[Parameter sensitivity for FuExoMLP hyperparameters.]{Parameter sensitivity to fusion weight $\alpha$, state-window length $L_s$, time ratio $\rho$, and future-mapper width $d_f$. Each curve averages two horizons. In the $L_s$ panel, 0/S/M/L/Full denote horizon-specific SCFM state-window lengths: $\{0,24,48,96,168\}$ for $F=24$, $\{0,24,90,360,720\}$ for $F=360$, $\{0,10,20,30,60\}$ for Colbun $F=10$, and $\{0,10,30,60,180\}$ for Colbun $F=30$.}
  
  \label{fig:sensitivity}
\end{figure*}

\begin{figure*}[width=\textwidth,pos=tp]
\rmfamily
  \centering

  \includegraphics[width=0.95\textwidth]{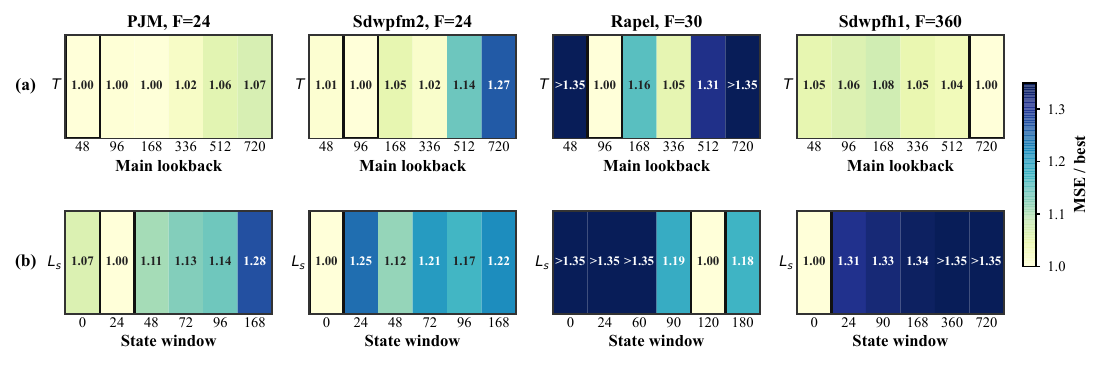}
  \caption{Lookback-window sensitivity. Columns correspond to PJM ($F=24$), Sdwpfm2 ($F=24$), Rapel ($F=30$), and Sdwpfh1 ($F=360$). Row (a) varies the main lookback $T$ (clipping the state window to $\min(L_s,T)$ when $T<L_s$), and row (b) varies the SCFM state window $L_s$ at each task's default $T$. Each tile reports MSE normalized by the minimum within the same row and task; darker colors indicate larger degradation. Annotations are rounded to two decimals, black outlines mark the exact minimum before rounding, and values above 1.35 are color-clipped and labeled as $>1.35$.}
  
  \label{fig:lookback}
\end{figure*}

\FigureRef{fig:sensitivity} varies branch fusion weight $\alpha$, state-window length $L_s$, time-injection ratio $\rho$, and future-mapper hidden dimension $d_f$. \FigureRef{fig:lookback} varies two history lengths with distinct roles: the main lookback $T$ controls the target history available for endogenous projection, while $L_s$ controls the recent state available to the future mapper.

\subsubsection{Parameter sensitivity}
\label{sec:param_sensitivity}
Intermediate $\alpha$ values perform well across the displayed settings by combining endogenous and future-condition candidates. Increasing $L_s$ does not yield monotonic gains, as compact state windows are often sufficient. The response to $\rho$ varies substantially across datasets, lowering MSE on some tasks while raising it on others. Medium $d_f$ values generally suffice, showing that extra mapper width does not consistently reduce error.

In the post-hoc sensitivity analysis across 24 tasks, 19 attain their lowest MSE at $\alpha\leq0.5$, assigning at least half the fusion weight to the future-condition branch. For time injection, 11 tasks favor $\rho=0$ and 6 favor $\rho=0.1$, supporting a selectable rather than mandatory time-aware candidate; \AppendixRef{app:param_pref} reports the full distributions.

\subsubsection{Main and state lookback window analysis}
\label{sec:lookback_analysis}

Longer main lookback windows do not consistently reduce MSE (\FigureRef[(a)]{fig:lookback}). PJM stays nearly flat for $T\leq168$ and varies by at most 7\% up to $T=720$. Among the six lookbacks tested, Rapel-30 reaches its lowest MSE at $T=96$ (where $L_s$ is clipped to 96), whereas MSE rises by more than 35\% at $T=48$ (with $L_s=48$) and at $T=720$.

On Sdwpfm2-24 and Sdwpfh1-360, where $\alpha=\rho=L_s=0$ so predictions use only aligned future covariates, varying $T$ still alters the rolling training-window start index and optimization trajectory, causing up to 27\% variation on Sdwpfm2-24 and 8\% on Sdwpfh1-360.

State-window effects likewise differ across domains (\FigureRef[(b)]{fig:lookback}): PJM favors a compact state ($L_s=24$), Rapel reaches its minimum at $L_s=120$ with both shorter windows and full history ($L_s=180$) increasing MSE, and any nonzero state window ($L_s>0$) raises error on both wind tasks. Setting $T$ and $L_s$ independently therefore accommodates distinct memory scales across tasks. \AppendixRef{app:lookback_baselines} compares raw-MSE main-lookback curves against adapted XLinear, CrossLinear, and TimeXer.

\subsection{Task regimes and future-condition alignment}
\label{sec:task_alignment}

\begin{figure}[pos=tp]
\rmfamily
  \centering
  
  \includegraphics[width=\linewidth]{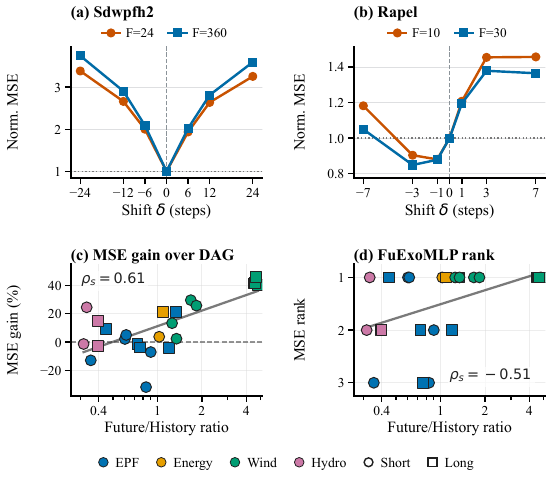}
  \caption{Normalized MSE under shifts of the future covariates on (a) Sdwpfh2 and (b) Rapel. Panels (c) and (d) relate the Future/History ratio to MSE gain over DAG and FuExoMLP's MSE rank. Colors in (c) and (d) indicate domains. Circles and squares mark the shorter and longer horizons within each dataset, respectively.}
  
  \label{fig:alignment}
\end{figure}
To diagnose what drives FuExoMLP's varying margins across tasks, we first test how strongly trained models rely on exact temporal alignment of future covariates. Keeping each task's main checkpoint, forecast origins, and target histories fixed, we shift only the future covariate window at evaluation by $\delta$ steps ($\delta\in\{-24,-12,-6,0,6,12,24\}$ for hourly and half-hourly datasets; $\delta\in\{-7,-3,-1,0,1,3,7\}$ for daily hydropower), clipping boundary starts to the nearest valid index and normalizing MSE by its zero-shift value. As shown in \FigureRef[(a)--(b)]{fig:alignment}, both Sdwpfh2 horizons achieve their lowest MSE at $\delta=0$ and degrade sharply under any shift, confirming strong reliance on aligned same-step weather inputs; by contrast, Rapel reaches its lowest tested MSE at $-1$ day for $F=10$ and $-3$ days for $F=30$, indicating that the fitted model favors slightly lagged covariate alignment.

\begin{figure*}[width=\textwidth,pos=tp]
\rmfamily
\centering
\includegraphics[width=0.90\textwidth]{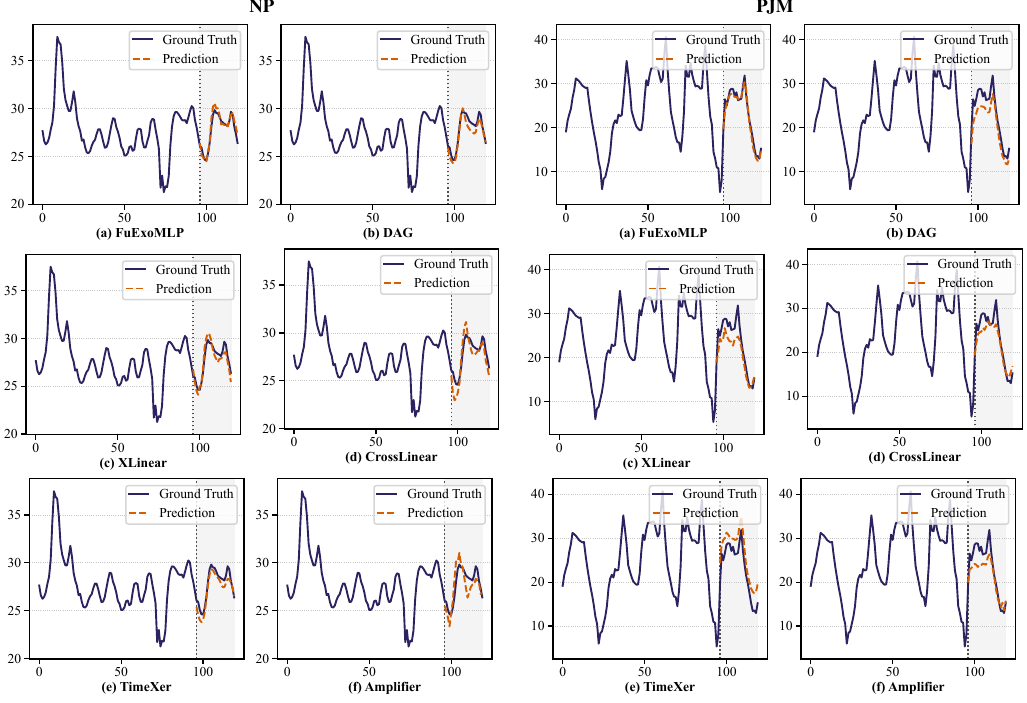}
\caption{Qualitative forecasts on NP (left two columns) and PJM (right two columns), with six models labeled (a)--(f) per dataset. Panels show the last 96 of 168 historical steps and the 24-step forecast; FuExoMLP uses the full history. Gray regions and dashed lines indicate prediction windows and their boundaries.}
\label{fig:vis_np}
\label{fig:vis_pjm}
\end{figure*}

Next, we compare the strength of future-covariate signals relative to historical target signals via the Future/History ratio, dividing a shift-tolerant exogenous correlation score by the best-lag history score, and quantify alignment sensitivity by the max-shift penalty (the largest relative MSE rise across the six nonzero shifts). Across all 24 tasks (\FigureRef[(c)--(d)]{fig:alignment} and \TableRef{tab:task_regime_stats}), higher Future/History ratios correlate with larger MSE gains over DAG (Spearman $\rho_s=0.609$) and better MSE ranks ($\rho_s=-0.513$), while larger max-shift penalties also correlate with gains over DAG ($\rho_s=0.566$).

Excluding the eight wind-power tasks lowers the ratio--gain correlation from $\rho_s=0.609$ to $-0.035$. Overall, these diagnostics show that FuExoMLP's largest margins arise in regimes where future covariates provide stronger, tightly aligned signals than target history alone, whereas outcomes in the remaining domains depend more on task-specific structure (\AppendixRef{app:task_regime_details} provides full alignment curves, domain breakdowns, and the diagnostic protocol).

\begin{table}[pos=tp]
\rmfamily\footnotesize
\centering
\caption{Spearman correlations across 24 tasks with 95\% dataset-bootstrap confidence intervals (CIs). MSE gain is relative to DAG, and lower ranks favor FuExoMLP. Same-time correlation compares covariates and targets at the same step; max-shift penalty is the largest relative MSE rise across nonzero shifts.}
\label{tab:task_regime_stats}
\setlength{\tabcolsep}{2pt}
\renewcommand{\arraystretch}{1.12}
\begin{tabularx}{\columnwidth}{@{}>{\raggedright\arraybackslash}Xrr@{}}
\toprule
Relationship & Spearman $\rho_s$ & 95\% CI\\
\midrule
Future/History ratio vs. MSE gain & 0.609 & [0.063, 0.879]\\
Future/History ratio vs. MSE rank & -0.513 & [-0.731, -0.101]\\
Same-time correlation vs. MSE gain & 0.483 & [0.056, 0.756]\\
Max-shift penalty vs. MSE gain & 0.566 & [0.139, 0.848]\\
\bottomrule
\end{tabularx}
\end{table}

\subsection{Qualitative forecasts}
\label{app:vis}
\FigureRef{fig:vis_np} shows representative prediction windows on NP (left) and PJM (right). While most methods track the main short-term fluctuations on NP, peak amplitudes and post-peak recoveries diverge more visibly on PJM, where FuExoMLP closely tracks both the sharp price ramps and the subsequent drawdowns across the displayed window.

\section{Conclusion}
\label{sec:conclusion}

We presented FuExoMLP, a lightweight MLP architecture for TSF-X that decouples historical target projection from future-covariate mapping. Rather than mixing covariates jointly across the entire forecast horizon, FuExoMLP pairs its endogenous trajectory branch (ETP) with a horizon-local, state-conditioned mapper (SCFM), which applies shared parameters independently at each step and conditions on a compact recent-state summary to capture non-additive state--exogenous responses. A separate time-aware branch (SFTA) incorporates future calendar encodings when beneficial, and fixed-weight branch fusion combines these candidates at linear horizon complexity, allowing the future-condition branch to also attach cleanly to external backbones as FuExoAdapter. Theoretical analysis clarifies when horizon-local inputs preserve Bayes risk and how state conditioning expands expressivity. Across 12 public datasets and a provincial day-ahead load case, controlled studies verify the advantages of horizon-local and state-conditioned mapping over matched full-window and additive controls; overall, FuExoMLP improves accuracy over nine baselines (15.7\%/11.5\% lower mean MSE/MAE than DAG), transfers effectively via FuExoAdapter, and cuts provincial load MSE by 21.7\% using about 15\% of DAG's step time and 11\% of its peak GPU memory.

For operational energy forecasting systems under frequent rolling retraining, these design properties favor starting with horizon-local mapping and evaluating full-window alternatives when cross-horizon improvement (CHI) is strongly positive. Recent-state conditioning and SFTA should likewise be configured selectively by task, as all eight wind-power tasks omit recent state ($L_s=0$) and SFTA gains vary across tasks. Several limitations remain: the evaluated benchmarks target single-series prediction ($N=1$), task-level parameters ($\alpha$, $\rho$, and $L_s$) remain fixed rather than adapted per forecast origin, and the public wind tasks rely on retrospective ERA5 reanalysis rather than operational multi-day NWP forecasts whose skill decays with lead time. Future work will extend FuExoMLP to multi-target spatial coupling, reliability-aware weighting of imperfect future covariates, and instance-adaptive state and fusion mechanisms.

\appendix
\setlength{\dbltextfloatsep}{8pt plus 2pt minus 2pt}
\setlength{\dblfloatsep}{7pt plus 2pt minus 2pt}
\setlength{\textfloatsep}{8pt plus 2pt minus 2pt}
\setlength{\intextsep}{6pt plus 2pt minus 2pt}
\makeatletter
\let\FuExoNormalSecCntFormat\@seccntformat
\renewcommand\@seccntformat[1]{%
  \ifstrequal{#1}{section}{Appendix~\thesection.\hskip 0.5em}{\FuExoNormalSecCntFormat{#1}}}
\makeatother
\numberwithin{equation}{section}
\numberwithin{table}{section}
\numberwithin{figure}{section}

\Needspace{6\baselineskip}
\section{Proofs of the theoretical results}
\label{app:theory_proofs}

\subsection{Proof of Theorem 1}
The Bayes-optimal prediction at step $t$ is the conditional mean under squared loss and a component-wise conditional median under absolute loss. Equation~\eqref{eq:conditional-horizon-locality} implies
\begin{equation}
\begin{aligned}
&P\!\left(Y^{endo}_{:,t}\mid \mathcal{H},Y^{exo}_{:,1:F},\Phi_{1:F}\right)\\
&\quad=P\!\left(Y^{endo}_{:,t}\mid \mathcal{H},Y^{exo}_{:,t},\Phi_t\right).
\end{aligned}
\end{equation}
Thus, a conditional mean or median determined solely by horizon-local inputs remains Bayes-optimal given the full future window, and summing per-step risks yields Eq.~\eqref{eq:horizon-local-risk}.

\subsection{Proof of Proposition 1}
Let $\mathcal{F}_t=\sigma(\mathcal{H},Y^{exo}_{:,1:F},\Phi_{1:F})$ and $\mathcal{G}_t=\sigma(\mathcal{H},Y^{exo}_{:,t},\Phi_t)$. Since $\mathcal{G}_t\subseteq\mathcal{F}_t$, the tower property gives $m_t^{\mathrm{local}}=\mathbb{E}[m_t^{\mathrm{full}}\mid\mathcal{G}_t]$. The Pythagorean identity for conditional expectation yields
\begin{equation}
\begin{aligned}
&\mathbb{E}\!\left[
\left\|Y^{endo}_{:,t}-m_t^{\mathrm{local}}\right\|_2^2
\right]\\
&\quad=
\mathbb{E}\!\left[
\left\|Y^{endo}_{:,t}-m_t^{\mathrm{full}}\right\|_2^2
\right]
+
\mathbb{E}\!\left[
\left\|m_t^{\mathrm{full}}-m_t^{\mathrm{local}}\right\|_2^2
\right].
\end{aligned}
\end{equation}
Summing over steps proves Eq.~\eqref{eq:horizon-local-excess-risk}, and the equality condition follows from nonnegativity; under Eq.~\eqref{eq:conditional-horizon-locality}, matching conditional distributions imply equal conditional means.

\subsection{State-conditioned function class}
Within the same MLP family, the state-conditioned function class contains the exogenous-only class. The inclusion is strict on a product input domain containing distinct state values that the MLP family can distinguish.

\noindent\emph{Proof.}
Setting all weights connected to $s$ to zero reduces $f_{\theta}([Y^{exo}_{:,t};s])$ to an exogenous-only mapper, so the function class includes $g_{\phi}(Y^{exo}_{:,t})$. For strictness, consider two distinguishable states $s_a\neq s_b$ paired with the same future condition $y$ in the product domain. An exogenous-only mapper gives the same output $g_{\phi}(y)$ at both inputs. For a GELU MLP with at least two hidden units per layer in deterministic prediction mode, an affine witness is
\begin{equation}
  f_{\theta}([y;s])=u^\top y+v^\top s ,
\end{equation}
with $v^\top s_a\neq v^\top s_b$. Such a witness is representable using paired hidden units, since $\operatorname{GELU}(a)-\operatorname{GELU}(-a)=a$. Thus, SCFM can represent predictions that vary with state under the same future condition.

\Needspace{9\baselineskip}
\section{Datasets and evaluation details}
\label{app:dataset_details}

\subsection{Public benchmark details}
\label{app:public_protocol}
\TableRef{tab:datasets} lists the 12 public datasets from the DAG benchmark \parencite{dag2026}. Length denotes timestamps per variable, and lookback/horizon settings are paired in order. All datasets have a single target and chronological 7:1:2 training/validation/test splits. Normalization uses training-set statistics, and errors are averaged over rolling test windows.

The five electricity-price datasets predict the price series using two supplied load, wind-power, or generation forecast channels. Energy predicts Chilean thermoelectric generation using five aligned generation series: battery, geothermal, hydroelectric, solar, and wind. The four Sdwpf datasets predict wind-turbine active power using six ERA5 meteorological features: temperature, pressure, humidity, wind speed, wind direction, and precipitation. These wind covariates are retrospective reanalysis inputs. Colbun and Rapel predict daily reservoir water levels using precipitation and tributary inflow. The public evaluation uses the prediction-window covariates provided by the benchmark; the province-level operational case uses a separate, non-public dataset.

\begin{table*}[width=\textwidth,pos=tp,belowcap=2pt]
\rmfamily\footnotesize
\centering
\caption{Dataset statistics. \#Ex. denotes the number of exogenous variables; EPF denotes electricity price forecasting. Lookback and horizon settings are paired in order. All datasets use chronological 7:1:2 training/validation/test splits.}
\label{tab:datasets}
\setlength{\tabcolsep}{3pt}
\renewcommand{\arraystretch}{1.04}
\begin{tabular*}{\textwidth}{@{\extracolsep{\fill}}llccrccll@{}}
\toprule
Dataset & Domain & \#Ex. & Freq. & Length & Lookback & Horizon & Target & Exogenous variables\\
\midrule
NP & EPF & 2 & 1 h & 52,416 & 168/720 & 24/360 & Price & Grid load; wind power\\
PJM & EPF & 2 & 1 h & 52,416 & 168/720 & 24/360 & Price & System load; COMED load\\
BE & EPF & 2 & 1 h & 52,416 & 168/720 & 24/360 & Price & Generation; system load\\
FR & EPF & 2 & 1 h & 52,416 & 168/720 & 24/360 & Price & Generation; system load\\
DE & EPF & 2 & 1 h & 52,416 & 168/720 & 24/360 & Price & Wind power; Amprion zonal load\\
Energy & Energy & 5 & 1 h & 13,064 & 168/720 & 24/360 & Thermoelectric & Battery; geothermal; hydro; solar; wind\\
Sdwpfm1 & Wind & 6 & 30 min & 29,281 & 168/720 & 24/360 & Active power & ERA5 meteorological features\\
Sdwpfm2 & Wind & 6 & 30 min & 29,281 & 168/720 & 24/360 & Active power & ERA5 meteorological features\\
Sdwpfh1 & Wind & 6 & 1 h & 14,641 & 168/720 & 24/360 & Active power & ERA5 meteorological features\\
Sdwpfh2 & Wind & 6 & 1 h & 14,641 & 168/720 & 24/360 & Active power & ERA5 meteorological features\\
Colbun & Hydro & 2 & 1 d & 2,958 & 60/180 & 10/30 & Water level & Precipitation; tributary inflow\\
Rapel & Hydro & 2 & 1 d & 3,366 & 60/180 & 10/30 & Water level & Precipitation; tributary inflow\\
\bottomrule
\end{tabular*}
\end{table*}

\subsection{Province-level data and efficiency protocol}
\label{app:province_protocol}
The province-level case uses 15-minute grid load from 00:15 on January 1, 2023 through 00:00 on January 4, 2025 (70,464 observations), with a chronological training/\allowbreak validation/\allowbreak test split of approximately 21:2:1, a 672-step lookback, and a 96-step forecast horizon. Operational day-ahead weather forecasts from GFS, ICON, and ECMWF IFS cover 46 locations and 17 meteorological attributes, yielding 782 raw weather fields. For each prediction origin, only the latest forecasts issued before that origin are used, and matching meteorological attributes are averaged across available sources and locations to form 17 weather channels shared by all compared models.

Province-level batch sizes are 64 for FuExoMLP, DAG, PatchTST, XLinear, and TiDE. TimeXer uses 48, CrossLinear and DLinear use 96, and Amplifier uses 32. We measured training time per iteration and peak GPU memory on the same hardware for each configuration. The dataset belongs to an industry partner and is unavailable for public release under confidentiality and power-system security restrictions.

\section{Local--Global configurations and predictive-utility probes}
\label{app:local_global_details}

\begin{table*}[width=\textwidth,pos=tp,belowcap=2pt]
\rmfamily\footnotesize
\centering
\caption{Task settings, MSE, and cross-horizon predictive utility. Global-P matches future-mapper parameters. Global-C also matches forward computation. Bold indicates the lowest unrounded MSE for each task.}
\label{tab:app_local_global_full}
\setlength{\tabcolsep}{1.2pt}
\renewcommand{\arraystretch}{1.04}
\begin{tabular*}{\textwidth}{@{\extracolsep{\fill}}lrrrrrrrr@{\hskip 10pt}lrrrrrrrr@{}}
\toprule
Dataset & $F$ & $L_s$ & $\alpha$ & $\rho$ & Local & Global-P & Global-C & CHI & Dataset & $F$ & $L_s$ & $\alpha$ & $\rho$ & Local & Global-P & Global-C & CHI\\
\cmidrule(r){1-9}\cmidrule(l){10-18}
NP & 24 & 34 & 0.95 & 1 & \textbf{0.228} & 0.249 & 0.298 & 0.244 & Sdwpfm1 & 24 & 0 & 0 & 0 & \textbf{0.304} & 0.405 & 0.400 & 0.104\\
NP & 360 & 180 & 0.95 & 0.55 & \textbf{0.473} & 0.637 & 0.648 & 0.161 & Sdwpfm1 & 360 & 0 & 0 & 0 & \textbf{0.290} & 0.735 & 0.452 & -0.093\\
PJM & 24 & 24 & 0.25 & 0.05 & 0.061 & \textbf{0.055} & 0.056 & 0.273 & Sdwpfm2 & 24 & 0 & 0 & 0 & \textbf{0.363} & 0.441 & 0.417 & 0.081\\
PJM & 360 & 360 & 0.45 & 1 & \textbf{0.102} & 0.140 & 0.121 & 0.004 & Sdwpfm2 & 360 & 0 & 0 & 0 & \textbf{0.348} & 0.843 & 0.528 & -0.119\\
BE & 24 & 96 & 0.525 & 1 & \textbf{0.353} & 0.372 & 0.366 & 0.132 & Sdwpfh1 & 24 & 0 & 0.6 & 0 & \textbf{0.287} & 0.378 & 0.360 & 0.013\\
BE & 360 & 180 & 0.95 & 1 & \textbf{0.492} & 0.685 & 0.732 & -0.058 & Sdwpfh1 & 360 & 0 & 0 & 0 & \textbf{0.284} & 0.783 & 0.479 & -0.151\\
FR & 24 & 96 & 0.35 & 0.1 & \textbf{0.337} & 0.349 & 0.346 & 0.145 & Sdwpfh2 & 24 & 0 & 0.15 & 0 & \textbf{0.325} & 0.446 & 0.420 & 0.024\\
FR & 360 & 576 & 0.95 & 1 & \textbf{0.491} & 0.653 & 0.670 & -0.168 & Sdwpfh2 & 360 & 0 & 0 & 0 & \textbf{0.327} & 0.937 & 0.493 & -0.215\\
DE & 24 & 168 & 0.325 & 0.6 & 0.365 & \textbf{0.360} & 0.370 & 0.299 & Colbun & 10 & 60 & 0 & 0 & \textbf{0.046} & 0.052 & 0.065 & 0.347\\
DE & 360 & 180 & 0.55 & 0.25 & \textbf{0.480} & 0.572 & 0.535 & 0.162 & Colbun & 30 & 60 & 0.05 & 0 & 0.139 & 0.100 & \textbf{0.096} & 0.528\\
Energy & 24 & 96 & 0.2 & 0.5 & \textbf{0.076} & 0.159 & 0.297 & -0.084 & Rapel & 10 & 20 & 0.2 & 0 & \textbf{0.153} & 0.272 & 0.162 & -0.093\\
Energy & 360 & 90 & 0.65 & 1 & \textbf{0.133} & 0.224 & 0.249 & -0.845 & Rapel & 30 & 120 & 0.35 & 0.3 & 0.262 & \textbf{0.230} & 0.300 & -0.014\\
\bottomrule
\end{tabular*}
\end{table*}

In \TableRef{tab:app_local_global_full}, $F$ and $L_s$ denote the forecast horizon and recent-state window, while $\alpha$ and $\rho$ weight ETP and the time-aware candidate, respectively. Sixteen tasks use a recent state $s$, whereas all eight wind tasks set $L_s=0$ (six also set $\alpha=\rho=0$, relying solely on aligned future covariates). Calendar features are denoted by $\Phi_t$; MSE and MAE are evaluated on the original rolling test windows, and CHI compares local versus full-window predictive utility via separate Ridge probes.

Local applies separate horizon-shared mappers independently to $[Y^{exo}_{:,t};s]$ and its time-aware counterpart. Global-P flattens the full future-condition window and outputs the complete trajectory, with hidden widths chosen to match future-mapper parameters. Global-C applies a shared mapper at each horizon step, taking the flattened full future-exogenous window, the current-step exogenous query, and the recent-state representation when enabled; its time-aware path also receives full-window and current-step time features. Global-C matches both mapper parameters and forward computation, with all other settings matching each task's Local setup.

Mean future-mapper parameter counts are 540,285 for Local, 539,555 for Global-P, and 540,582 for Global-C. Their mean total forward costs are 57.960, 4.498, and 57.867 MFLOPs per sample, estimated analytically as twice the linear-layer multiply--accumulate count. Global-C's largest task-wise differences from Local are 4.33\% in mapper parameters and 1.04\% in total forward FLOPs. Both Global-P and Global-C lower MSE on PJM-24 and Colbun-30; on Colbun-30, they reduce MSE by 27.8\% and 30.5\%, respectively, relative to Local.

For the predictive-utility diagnostic, let $r$ denote the flattened recent-target window, with a minimum length of one observation. The local Ridge probe uses $r$, $Y^{exo}_{:,t}$, and $\Phi_t$ to predict $Y^{endo}_{:,t}$, whereas the global probe uses $r$, the full future-exogenous window, and all future time features to predict the trajectory. Both use the same sampled training, validation, and test windows, with normalization fitted on training data, and select Ridge regularization on validation data from $\{0.01,0.1,1,10,100,1000,10000\}$. CHI follows Eq.~\eqref{eq:chi}, and its Spearman correlation with each global mapper's relative MSE reduction, $(\mathrm{MSE}_{Local}-\mathrm{MSE}_{Global})/\mathrm{MSE}_{Local}$, is computed from unrounded values.

\section{State-conditioned mapping diagnostics}
\label{app:state_diagnostics}

\begin{table*}[width=\textwidth,pos=tp,belowcap=2pt]
\rmfamily\footnotesize
\centering
\caption{State-interaction control configurations and active future-mapper parameters. Widths are matched by parameter count without extra tuning.}
\label{tab:app_state_capacity}
\footnotesize
\setlength{\tabcolsep}{4pt}
\renewcommand{\arraystretch}{1.04}
\begin{tabular*}{\textwidth}{@{\extracolsep{\fill}}lrrrrrr@{}}
\toprule
Task & $L_s$ & $\alpha$ & $\rho$ & Full parameters & Additive parameters & Difference (\%)\\
\midrule
Colbun-10 & 60 & 0 & 0 & 132,353 & 132,802 & 0.339\\
Colbun-30 & 60 & 0.05 & 0 & 132,353 & 132,802 & 0.339\\
PJM-24 & 24 & 0.25 & 0.05 & 266,754 & 267,726 & 0.364\\
Energy-24 & 96 & 0.2 & 0.5 & 268,290 & 268,923 & 0.236\\
Energy-360 & 90 & 0.65 & 1 & 135,169 & 135,521 & 0.260\\
NP-24 & 34 & 0.95 & 1 & 134,401 & 134,924 & 0.389\\
Sdwpfh2-24 & 0 & 0.15 & 0 & 4,673 & 4,673 & 0.000\\
Sdwpfh1-24 & 0 & 0.6 & 0 & 17,537 & 17,537 & 0.000\\
\bottomrule
\end{tabular*}
\end{table*}

\subsection{Additive-State Local controls}
\label{app:additive_controls}
We evaluate six state-enabled tasks (Colbun-10/30, PJM-24, Energy-24/360, and NP-24) alongside two state-free controls using their selected $L_s=0$ settings (Sdwpfh1-24 and Sdwpfh2-24). Full is the original FuExoMLP network, whereas Additive uses the separable future mapper in Eq.~\eqref{eq:additive_control}. Both retain ETP, the state-encoder architecture, inputs, $\alpha$, $\rho$, and $L_s$. Hidden widths are chosen by parameter count alone to match active future mappers (\TableRef{tab:app_state_capacity}), excluding inactive candidates allocated by Full. At $L_s=0$, the additive restriction is vacuous and both models coincide.

Both controls are retrained from identical initial ETP and state-encoder weights using the main training procedure with L1 loss, the selected optimizer and learning-rate schedule, validation-based early stopping, and the best-validation checkpoint. The training loader drops the incomplete final batch, whereas validation and rolling evaluation retain it. Evaluation follows the original chronological split with stride 1 and at most 48,000 rolling windows, under which Full reproduces the main task scores.

\subsection{Four-point responses and input-pairing protocol}
\label{app:response_protocol}
\begin{table*}[width=\textwidth,pos=tp,belowcap=2pt]
\rmfamily\footnotesize
\centering
\caption{Four-point response summaries. Coverage is the accepted fraction of 1,536 attempted origin--position pairs per task. All responses use training-target standard-deviation units; the interquartile range (IQR) describes the distribution across accepted pairs.}
\label{tab:app_state_pair_support}
\footnotesize
\setlength{\tabcolsep}{4pt}
\renewcommand{\arraystretch}{1.04}
\begin{tabular*}{\textwidth}{@{\extracolsep{\fill}}lrrrrr@{}}
\toprule
Task & Pairs & Coverage (\%) & Median $|I_t^q|$ & IQR of $|I_t^q|$ & Median $|I_t|$\\
\midrule
Colbun-10 & 704 & 45.8 & 0.0073 & [0.0051, 0.0123] & 0.0073\\
Colbun-30 & 589 & 38.3 & 0.0585 & [0.0327, 0.0847] & 0.0556\\
PJM-24 & 1397 & 91.0 & 0.0200 & [0.0081, 0.0428] & 0.0150\\
Energy-24 & 180 & 11.7 & 0.0268 & [0.0105, 0.0509] & 0.0214\\
Energy-360 & 85 & 5.5 & 0.0263 & [0.0121, 0.0616] & 0.0092\\
NP-24 & 1232 & 80.2 & 0.8141 & [0.3820, 1.8555] & 0.0407\\
Sdwpfh2-24 & 1147 & 74.7 & 0.0000 & [0.0000, 0.0000] & 0.0000\\
Sdwpfh1-24 & 1149 & 74.8 & 0.0000 & [0.0000, 0.0000] & 0.0000\\
\bottomrule
\end{tabular*}
\end{table*}
For a fixed $\Phi_t$, let $q(s,e;\Phi_t)$ denote the future-condition candidate. We evaluate its four-point response using Eq.~\eqref{eq:state_interaction}.
With ETP fixed, the final-forecast response is obtained by scaling the branch response by the future-branch weight in Eq.~\eqref{eq:branch_fusion}. Responses use training-target standard-deviation units; this post-training diagnostic measures fitted-model sensitivity rather than physical causality.

\paragraph{Additive characterization.}
For a fixed $\Phi_t$, all four-point differences in Eq.~\eqref{eq:state_interaction} vanish on a product domain if and only if $q(s,e;\Phi_t)$ is additively separable in $s$ and $e$. Fixing reference values $s_0,e_0$, a zero four-point difference yields
\begin{equation}
q(s,e;\Phi_t)=q(s,e_0;\Phi_t)+q(s_0,e;\Phi_t)-q(s_0,e_0;\Phi_t),
\end{equation}
which is an additive representation; substitution establishes the reverse direction. This property motivates measuring state-dependent responses with finite input changes.

\paragraph{Outcome-independent input pairing.}
We fix 512 uniformly spaced test origins and positions $t\in\{1,\lfloor(F-1)/2\rfloor+1,F\}$. For each origin, state and exogenous donors are drawn from the same test split with donor origin at least $F$ steps earlier. Thus, their entire prediction windows end by the receiving origin. Hourly data require the same hour and weekday; daily data use season matching. All donors have circular day-of-year distance at most 60 days.

The recent target means of the state donor and the receiving window must differ by at least half the interquartile range of the training-window means. Their mean future-exogenous background has normalized root-mean-square distance at most 1.5 from the receiving window. Exogenous donors have root-mean-square distance at most 1.5 in training-standardized historical mean/trend features. We replace the complete same-step exogenous vector, retaining changes with normalized root-mean-square magnitude in $[0.25,2]$. Both original and replacement vectors must lie within the training marginal 0.5th--99.5th percentile bounds on every channel. All thresholds, calendar rules, and normalization statistics are fixed before evaluating responses.

Each accepted pair combines two observed histories and two observed same-step exogenous vectors, applying the same exogenous change under both states. The checkpoint, ETP history/output, future calendar marks, all other horizon inputs, fusion weights, and normalization remain fixed. Pair selection uses historical target observations and supplied covariates, without future target labels.

\paragraph{Numerical checks.}
Full and Additive use identical pair lists; \TableRef{tab:app_state_pair_support} summarizes the accepted pairs and response magnitudes. In training-target standard-deviation units, Additive's maximum branch response is $|I_t^q|=3.34\times10^{-6}$, consistent with floating-point cancellation. Both state-free tasks show zero interaction and identical Full/Additive forecasts, and perturbing one step's exogenous vector produces no response at other steps through the future branch. Fixed-ETP forward evaluation confirms this scaling within $4.77\times10^{-7}$.

\subsection{State--condition pairing}
\label{app:state_pairing}
We separately test sample-wise state--condition pairing using the state-enabled diagnostic variants and $L_s$ values in \TableRef{tab:app_state_pairing}. For example, Sdwpfh2-24 uses $L_s=0$ in the main comparison but $L_s=24$ in this diagnostic. With model parameters, ETP history, and future exogenous inputs fixed, we cyclically shift the SCFM state histories across samples within each test batch before encoding. This preserves the marginal state and future-condition distributions while breaking their sample-wise pairing. The table reports mismatched-state error divided by normal-pairing error, with median MSE/MAE ratios of 1.16/1.09. Ratios above one indicate degradation under this controlled mismatch.

\begin{table}[pos=H]
\rmfamily\footnotesize
\centering
\caption{State--condition pairing for state-enabled variants with the listed $L_s$. Ratios compare mismatched-state evaluation with normal pairing; higher ratios mean larger degradation.}
\label{tab:app_state_pairing}
\footnotesize
\setlength{\tabcolsep}{3.5pt}
\renewcommand{\arraystretch}{1.00}
\begin{tabular*}{\columnwidth}{@{\extracolsep{\fill}}cccc@{}}
\toprule
Dataset--horizon & $L_s$ & MSE ratio & MAE ratio\\
\midrule
Colbun-10 & 60 & 8.169 & 4.270\\
Colbun-30 & 60 & 2.807 & 2.161\\
PJM-24 & 24 & 1.205 & 1.111\\
Energy-24 & 96 & 1.110 & 1.064\\
Sdwpfh2-24 & 24 & 1.065 & 1.035\\
Energy-360 & 90 & 1.063 & 1.034\\
\midrule
Median & -- & \textbf{1.16} & \textbf{1.09}\\
\bottomrule
\end{tabular*}
\end{table}

\section{Auxiliary input analyses}
\label{app:input_checks}

\subsection{Input-source reliance under test-time corruption}
\label{app:input_source_reliance}

\begin{table*}[width=\textwidth,pos=tp,belowcap=2pt]
\rmfamily\footnotesize
\centering
\caption{Input-source reliance under test-time corruption. Each score averages two horizons before rounding, so clean means may differ by 0.001 from \TableRef{tab:main}'s rounded-row means. The same fitted weights are used for clean and perturbed inputs.}
\label{tab:app_missing}
\footnotesize
\setlength{\tabcolsep}{1.2pt}
\renewcommand{\arraystretch}{1.04}
\def\tblsep{\hspace{2.75pt}}
\begin{tabularx}{\textwidth}{@{}Q{0.12\textwidth}!{\tblsep}Q{0.075\textwidth}!{\tblsep}*{5}{YY!{\tblsep}}YY@{}}
\toprule
Input source & Strategy & \multicolumn{2}{c!{\tblsep}}{PJM} & \multicolumn{2}{c!{\tblsep}}{Colbun} & \multicolumn{2}{c!{\tblsep}}{Energy} & \multicolumn{2}{c!{\tblsep}}{Sdwpfh2} & \multicolumn{2}{c!{\tblsep}}{Sdwpfm1} & \multicolumn{2}{c}{Avg}\\
\cmidrule(lr){3-4}\cmidrule(lr){5-6}\cmidrule(lr){7-8}\cmidrule(lr){9-10}\cmidrule(lr){11-12}\cmidrule(lr){13-14}
\multicolumn{2}{c!{\tblsep}}{Metrics} & MSE & MAE & MSE & MAE & MSE & MAE & MSE & MAE & MSE & MAE & MSE & MAE\\
\midrule
\multirow{2}{*}{History Endog.} & Zeros & 4.497 & 0.806 & 1.124 & 0.939 & 0.181 & 0.342 & 0.331 & 0.386 & \textbf{0.297} & \textbf{0.366} & 1.286 & 0.568\\
 & Random & 4.706 & 0.948 & 0.671 & 0.711 & 0.402 & 0.495 & 0.330 & 0.387 & \textbf{0.297} & \textbf{0.366} & 1.281 & 0.581\\
\midrule
\multirow{2}{*}{Future Exog.} & Zeros & 0.198 & 0.282 & 0.148 & 0.201 & 0.783 & 0.779 & 0.912 & 0.776 & 0.838 & 0.760 & 0.576 & 0.559\\
 & Random & 0.211 & 0.320 & 0.140 & 0.196 & 1.590 & 1.074 & 1.016 & 0.792 & 0.938 & 0.744 & 0.779 & 0.625\\
\midrule
\multicolumn{2}{c!{\tblsep}}{FuExoMLP} & \textbf{0.082} & \textbf{0.176} & \textbf{0.092} & \textbf{0.148} & \textbf{0.104} & \textbf{0.254} & \textbf{0.326} & \textbf{0.380} & \textbf{0.297} & \textbf{0.366} & \textbf{0.180} & \textbf{0.265}\\
\bottomrule
\end{tabularx}
\end{table*}

\begin{table}[pos=tp,belowcap=2pt]
\rmfamily\footnotesize
\centering
\caption{Full-input variants with historical exogenous injection on all 12 datasets, averaged over two horizons per dataset.}
\label{tab:app_hist_exog}
\footnotesize
\setlength{\tabcolsep}{1.0pt}
\renewcommand{\arraystretch}{1.04}
\def\tblsep{\hspace{2.35pt}}
\begin{tabularx}{\columnwidth}{@{}Q{0.145\columnwidth}!{\tblsep}*{3}{YY!{\tblsep}}YY@{}}
\toprule
Models & \multicolumn{2}{c!{\tblsep}}{FuExoMLP} & \multicolumn{2}{c!{\tblsep}}{+HistExo} & \multicolumn{2}{c!{\tblsep}}{+HistExo-CA} & \multicolumn{2}{c}{+HistExo-Gate}\\
\midrule
Metrics & MSE & MAE & MSE & MAE & MSE & MAE & MSE & MAE\\
\midrule
NP & \textbf{0.350} & \textbf{0.360} & 0.528 & 0.482 & 0.402 & 0.399 & 0.636 & 0.576\\
PJM & \textbf{0.081} & \textbf{0.176} & 0.089 & 0.179 & 0.088 & 0.179 & 0.092 & 0.187\\
BE & \textbf{0.422} & \textbf{0.274} & 0.485 & 0.365 & 0.458 & 0.338 & 0.551 & 0.411\\
FR & \textbf{0.414} & \textbf{0.237} & 0.455 & 0.292 & 0.459 & 0.300 & 0.532 & 0.372\\
DE & \textbf{0.422} & \textbf{0.399} & 0.437 & 0.406 & 0.441 & 0.401 & 0.433 & 0.401\\
Energy & \textbf{0.105} & \textbf{0.255} & 0.245 & 0.391 & 0.611 & 0.607 & 0.215 & 0.354\\
Sdwpfm1 & \textbf{0.297} & \textbf{0.366} & 0.568 & 0.515 & 0.497 & 0.475 & 0.530 & 0.498\\
Sdwpfm2 & \textbf{0.355} & \textbf{0.397} & 0.639 & 0.551 & 0.607 & 0.530 & 0.672 & 0.552\\
Sdwpfh1 & \textbf{0.285} & \textbf{0.353} & 0.549 & 0.492 & 0.501 & 0.482 & 0.447 & 0.444\\
Sdwpfh2 & \textbf{0.326} & \textbf{0.381} & 0.615 & 0.538 & 0.585 & 0.521 & 0.476 & 0.462\\
Colbun & \textbf{0.092} & \textbf{0.148} & 0.191 & 0.275 & 0.262 & 0.278 & 0.316 & 0.308\\
Rapel & \textbf{0.208} & \textbf{0.269} & 0.346 & 0.359 & 0.302 & 0.345 & 0.303 & 0.350\\
\midrule
Average & \textbf{0.280} & \textbf{0.301} & 0.429 & 0.404 & 0.434 & 0.405 & 0.434 & 0.410\\
\bottomrule
\end{tabularx}
\end{table}

We diagnose input-source reliance by corrupting either the historical endogenous input or the future-exogenous input at test time, using the same checkpoint and rolling windows for all five conditions within each task. After training-set standardization, Zeros sets the selected source to zero and Random replaces it with independent $U(0,1)$ values (introducing both random variation and a positive mean shift on standardized inputs).

Both types of corruption raise mean error (\TableRef{tab:app_missing}). Disrupting target history has the largest effect on PJM and Colbun, whereas disrupting future covariates has a larger effect on Energy and wind power. For Sdwpfm1, both horizons use $L_s=\alpha=\rho=0$. Predictions therefore depend only on the aligned future covariates and remain identical under both history perturbations.

\subsection{Historical exogenous inputs}
\label{app:hist_exog}
We test historical exogenous inputs on all 24 tasks using three additional branches. ETP, SCFM/SFTA, trajectory fusion, optimizer, and base configurations remain fixed; the added branches receive no separate hyperparameter search. Let $T_h$ be the historical-exogenous window length, set to the model lookback $T$. +HistExo encodes this historical window using a non-attention MLP:
\begin{equation}
  h^{exo}=\mathrm{MLP}_{hexo}\left(\mathrm{Flatten}(X^{exo}_{:,T-T_h+1:T})\right).
\end{equation}
+HistExo-CA (cross-attention) projects historical exogenous vectors into attention tokens and uses the mean historical endogenous state $\overline{X}^{endo}$ as the query:
\begin{equation}
\begin{aligned}
  q &= W_q\overline{X}^{endo},\\
  H^{exo} &= \left(W_h X^{exo}_{:,T-T_h+1:T}\right)^\top,\\
  c &= \mathrm{MHA}(q^\top,H^{exo},H^{exo})^\top.
\end{aligned}
\end{equation}
Here MHA is multi-head attention \parencite{vaswani2017attention}; +HistExo-CA uses $h^{exo}=c$, while +HistExo-Gate gates it:
\begin{equation}
  g=\sigma(\mathrm{MLP}([q;c])),\quad h^{exo}=g\odot c .
\end{equation}
In all three variants, $h^{exo}$ is copied to every horizon step and concatenated with the future-condition input before SCFM/SFTA. Historical and prediction-window exogenous variables share the same normalization. Under fixed base settings, all three variants raise mean MSE from 0.280 to 0.429--0.434 and MAE from 0.301 to 0.404--0.410 (\TableRef{tab:app_hist_exog}).

\section{Task-wise consistency}
\label{app:consistency}

\subsection{Task-wise ranking and paired comparisons}
\label{app:rank_sig}
\label{sec:consistency}
\begin{table}[pos=tp,belowcap=2pt]
\rmfamily\footnotesize
\centering
\caption{(a) Average ranks and mean errors over 24 tasks; lower is better. (b) Dataset-level paired comparisons after averaging two horizons; $p$-values use Holm correction across nine baselines per metric. $\Delta$ is baseline error minus FuExoMLP error.}
\label{tab:app_rank}
\label{tab:app_wilcoxon}
\footnotesize
\setlength{\tabcolsep}{2pt}
\renewcommand{\arraystretch}{0.97}
\begin{minipage}[t]{\linewidth}
\centering
\textbf{(a) Average rank and error}\par\vspace{2pt}
\begin{tabularx}{\linewidth}{@{}lYYYY@{}}
\toprule
Model & \makecell{Rank\\MSE} & \makecell{Rank\\MAE} & \makecell{Mean\\MSE} & \makecell{Mean\\MAE}\\
\midrule
FuExoMLP & \textbf{1.500} & \textbf{1.625} & \textbf{0.280} & \textbf{0.301}\\
DAG & 2.354 & 2.000 & 0.332 & 0.340\\
XLinear & 5.021 & 5.479 & 0.369 & 0.394\\
CrossLinear & 5.667 & 6.062 & 0.383 & 0.404\\
xPatch & 5.792 & 4.979 & 0.403 & 0.386\\
TiDE & 6.562 & 6.188 & 0.394 & 0.391\\
TimeXer & 6.854 & 6.146 & 0.473 & 0.421\\
Amplifier & 7.021 & 7.396 & 0.399 & 0.422\\
DLinear & 7.104 & 7.667 & 0.408 & 0.425\\
PatchTST & 7.125 & 7.458 & 0.407 & 0.427\\
\bottomrule
\end{tabularx}
\end{minipage}\par\vspace{3pt}
\begin{minipage}[t]{\linewidth}
\centering
\textbf{(b) Paired consistency}\par\vspace{2pt}
\begin{tabularx}{\linewidth}{@{}lYYYY@{}}
\toprule
Baseline & $\Delta$ MSE & $\Delta$ MAE & $p_{\mathrm{MSE}}$ & $p_{\mathrm{MAE}}$\\
\midrule
DAG & 0.052 & 0.039 & 0.0186 & 0.1099\\
XLinear & 0.089 & 0.093 & 0.0044 & 0.0044\\
CrossLinear & 0.103 & 0.103 & 0.0044 & 0.0044\\
TimeXer & 0.193 & 0.120 & 0.0044 & 0.0044\\
TiDE & 0.114 & 0.090 & 0.0044 & 0.0044\\
xPatch & 0.123 & 0.085 & 0.0044 & 0.0044\\
Amplifier & 0.119 & 0.121 & 0.0044 & 0.0044\\
PatchTST & 0.127 & 0.126 & 0.0044 & 0.0044\\
DLinear & 0.128 & 0.124 & 0.0044 & 0.0044\\
\bottomrule
\end{tabularx}
\end{minipage}
\end{table}

\begin{table}[pos=tp]
\rmfamily\footnotesize
\centering
\caption{Repeated-run stability of FuExoMLP and DAG. Results are mean $\pm$ standard deviation over three independent training runs; lower is better. Average rows report mean errors across dataset--horizon tasks and average per-task standard deviations.}
\label{tab:run_stability}
\setlength{\tabcolsep}{1.4pt}
\renewcommand{\arraystretch}{0.96}
\begin{tabular*}{\linewidth}{@{\extracolsep{\fill}}llccc@{}}
\toprule
Dataset & Horizon & Metric & FuExoMLP & DAG\\
\midrule
\multirow{4}{*}{NP} & \multirow{2}{*}{24} & MSE & $0.252\pm0.026$ & $0.207\pm0.004$\\
 &  & MAE & $0.309\pm0.033$ & $0.242\pm0.007$\\
 & \multirow{2}{*}{360} & MSE & $0.531\pm0.050$ & $0.549\pm0.017$\\
 &  & MAE & $0.493\pm0.046$ & $0.468\pm0.010$\\
\multirow{4}{*}{PJM} & \multirow{2}{*}{24} & MSE & $0.062\pm0.001$ & $0.057\pm0.000$\\
 &  & MAE & $0.155\pm0.001$ & $0.143\pm0.000$\\
 & \multirow{2}{*}{360} & MSE & $0.101\pm0.001$ & $0.132\pm0.005$\\
 &  & MAE & $0.197\pm0.001$ & $0.219\pm0.002$\\
\multirow{4}{*}{BE} & \multirow{2}{*}{24} & MSE & $0.360\pm0.006$ & $0.362\pm0.003$\\
 &  & MAE & $0.246\pm0.003$ & $0.231\pm0.006$\\
 & \multirow{2}{*}{360} & MSE & $0.494\pm0.002$ & $0.503\pm0.018$\\
 &  & MAE & $0.307\pm0.001$ & $0.338\pm0.019$\\
\multirow{4}{*}{FR} & \multirow{2}{*}{24} & MSE & $0.338\pm0.001$ & $0.358\pm0.004$\\
 &  & MAE & $0.194\pm0.001$ & $0.173\pm0.001$\\
 & \multirow{2}{*}{360} & MSE & $0.494\pm0.004$ & $0.492\pm0.012$\\
 &  & MAE & $0.285\pm0.003$ & $0.284\pm0.009$\\
\multirow{4}{*}{DE} & \multirow{2}{*}{24} & MSE & $0.394\pm0.030$ & $0.287\pm0.006$\\
 &  & MAE & $0.392\pm0.018$ & $0.324\pm0.005$\\
 & \multirow{2}{*}{360} & MSE & $0.495\pm0.013$ & $0.476\pm0.026$\\
 &  & MAE & $0.435\pm0.007$ & $0.425\pm0.014$\\
\multirow{4}{*}{Energy} & \multirow{2}{*}{24} & MSE & $0.078\pm0.002$ & $0.081\pm0.005$\\
 &  & MAE & $0.220\pm0.004$ & $0.218\pm0.004$\\
 & \multirow{2}{*}{360} & MSE & $0.151\pm0.025$ & $0.228\pm0.073$\\
 &  & MAE & $0.312\pm0.025$ & $0.373\pm0.062$\\
\multirow{4}{*}{Sdwpfm1} & \multirow{2}{*}{24} & MSE & $0.306\pm0.004$ & $0.356\pm0.011$\\
 &  & MAE & $0.368\pm0.002$ & $0.395\pm0.005$\\
 & \multirow{2}{*}{360} & MSE & $0.299\pm0.008$ & $0.508\pm0.006$\\
 &  & MAE & $0.366\pm0.004$ & $0.538\pm0.014$\\
\multirow{4}{*}{Sdwpfm2} & \multirow{2}{*}{24} & MSE & $0.384\pm0.019$ & $0.405\pm0.029$\\
 &  & MAE & $0.410\pm0.011$ & $0.431\pm0.014$\\
 & \multirow{2}{*}{360} & MSE & $0.402\pm0.088$ & $0.631\pm0.091$\\
 &  & MAE & $0.419\pm0.036$ & $0.587\pm0.047$\\
\multirow{4}{*}{Sdwpfh1} & \multirow{2}{*}{24} & MSE & $0.302\pm0.015$ & $0.396\pm0.012$\\
 &  & MAE & $0.367\pm0.014$ & $0.435\pm0.005$\\
 & \multirow{2}{*}{360} & MSE & $0.295\pm0.012$ & $0.526\pm0.045$\\
 &  & MAE & $0.363\pm0.012$ & $0.564\pm0.037$\\
\multirow{4}{*}{Sdwpfh2} & \multirow{2}{*}{24} & MSE & $0.337\pm0.013$ & $0.467\pm0.018$\\
 &  & MAE & $0.394\pm0.011$ & $0.485\pm0.015$\\
 & \multirow{2}{*}{360} & MSE & $0.339\pm0.012$ & $0.665\pm0.066$\\
 &  & MAE & $0.389\pm0.012$ & $0.626\pm0.036$\\
\multirow{4}{*}{Colbun} & \multirow{2}{*}{10} & MSE & $0.051\pm0.005$ & $0.060\pm0.001$\\
 &  & MAE & $0.100\pm0.006$ & $0.095\pm0.003$\\
 & \multirow{2}{*}{30} & MSE & $0.140\pm0.002$ & $0.160\pm0.024$\\
 &  & MAE & $0.200\pm0.002$ & $0.240\pm0.036$\\
\multirow{4}{*}{Rapel} & \multirow{2}{*}{10} & MSE & $0.169\pm0.031$ & $0.160\pm0.010$\\
 &  & MAE & $0.213\pm0.018$ & $0.209\pm0.012$\\
 & \multirow{2}{*}{30} & MSE & $0.292\pm0.033$ & $0.319\pm0.024$\\
 &  & MAE & $0.332\pm0.007$ & $0.402\pm0.016$\\
\midrule
\multirow{2}{*}{Average} & \multirow{2}{*}{All} & MSE & $\mathbf{0.294\pm0.017}$ & $0.349\pm0.021$\\
 &  & MAE & $\mathbf{0.311\pm0.012}$ & $0.352\pm0.016$\\
\bottomrule
\end{tabular*}
\end{table}

\TableRef[(a)]{tab:app_rank} reports mean ranks across 24 tasks. To account for differences in error scale across datasets, we rank models separately for each task and metric and assign average ranks to ties. FuExoMLP has the lowest mean rank for both MSE (1.50) and MAE (1.63).

For paired comparisons, we average the two horizon errors within each dataset (12 pairs per baseline) and apply exact two-sided Wilcoxon signed-rank tests with Holm correction across the nine baselines per metric. Here $\Delta$ is baseline error minus FuExoMLP error, so positive values favor FuExoMLP; \TableRef[(b)]{tab:app_wilcoxon} reports adjusted $p$-values (0.0186/0.1099 for MSE/MAE against DAG). Because the four wind datasets share underlying turbine data across sampling resolutions, the 12 paired differences may be dependent, and we interpret these $p$-values as benchmark-level consistency checks.

\subsection{Repeated-run stability}
\label{sec:run_stability}
\TableRef{tab:run_stability} reports three-seed reruns (seeds 2021, 2022, and 2023) of FuExoMLP and DAG across all 24 tasks. FuExoMLP achieves lower mean MSE/MAE (0.294/0.311 vs.\ 0.349/0.352) and smaller average per-task standard deviations (0.017/0.012 vs.\ 0.021/0.016).

Standard deviations are small on PJM, BE, FR, Sdwpfm1, Sdwpfh1, and Colbun, with greater variation on NP, Rapel, and some long-horizon tasks. The aggregate ordering therefore agrees with the main forecasting results, while individual task gaps and variability differ.

\section{Extended parameter and window analyses}
\label{app:extended_windows}

\subsection{Fusion and time-injection preferences}
\label{app:param_pref}

\begin{figure}[pos=tp]
\rmfamily
\centering
\includegraphics[width=0.82\linewidth]{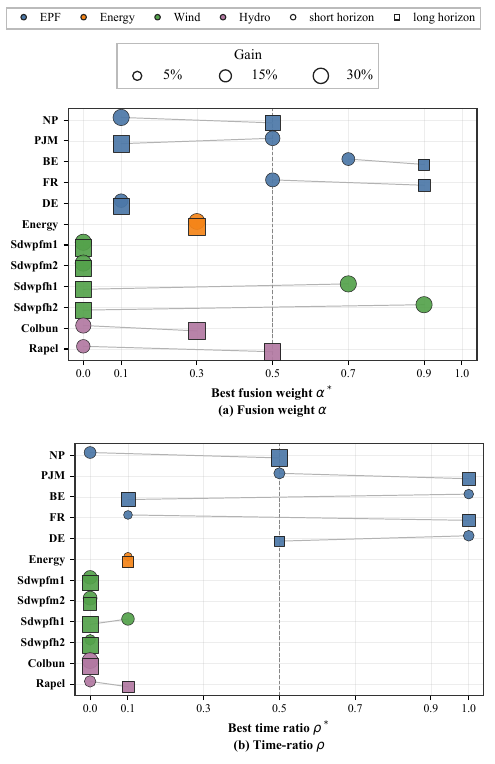}
\caption{Lowest-MSE $\alpha$ (top) and $\rho$ (bottom) settings within the post-hoc sensitivity grids over 24 dataset--horizon tasks. Legends identify domains and horizons; point size denotes the MSE reduction from the worst setting on the same task.}
\label{fig:param_pref}
\end{figure}
We evaluate $\alpha,\rho\in\{0,0.1,0.3,0.5,0.7,0.9,1\}$ across all 24 tasks using the sensitivity-study base settings (\FigureRef{fig:param_pref}), displaying the lowest-MSE grid choices alongside the main configurations in \AppendixRef{app:local_global_details}. Nineteen tasks favor $\alpha\le0.5$, placing at least half the trajectory-fusion weight on the future-condition branch. For time injection, 11 tasks favor $\rho=0$ and 6 favor $\rho=0.1$, mainly in wind and hydropower, whereas several electricity-price tasks favor larger values, reflecting task-dependent demand for the time-aware candidate.

\Needspace{5\baselineskip}
\subsection{Main-lookback baseline comparisons}
\label{app:lookback_baselines}

\begin{figure*}[width=\textwidth,pos=tp]
\rmfamily
  \centering
  \includegraphics[width=0.92\textwidth]{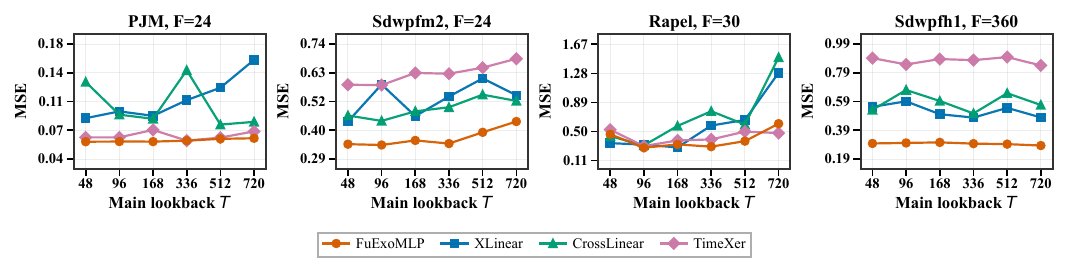}
  \caption{Main-lookback comparison. Curves report raw MSE as the main lookback $T$ varies under the same four representative tasks. FuExoMLP is compared with adapted XLinear, CrossLinear, and TimeXer.}
  
  \label{fig:lookback_baselines}
\end{figure*}

The raw-MSE curves in \FigureRef{fig:lookback_baselines} compare FuExoMLP with adapted XLinear, CrossLinear, and TimeXer across main lookbacks $T$. FuExoMLP stays below all three adapted baselines across the tested lookbacks on PJM-24, Sdwpfm2-24, and Sdwpfh1-360, while on Rapel-30 it remains competitive at intermediate lookbacks before rising moderately at $T=720$, staying well below XLinear and CrossLinear.

\section{Horizon-level FuExoAdapter results}
\label{app:fuexoadapter}
\begin{table*}[width=\textwidth,pos=tp]
\rmfamily\footnotesize
  \centering
  \caption{Horizon-level FuExoAdapter results on historical-input forecasting backbones. Bold marks the lowest error among the three variants within each backbone--task setting.}
  \label{tab:fuexoadapter_generality}
  \footnotesize
  \setlength{\tabcolsep}{1.0pt}
  \renewcommand{\arraystretch}{1.00}
  \def\adaptersep{\hspace{2.5pt}}
  \def\adpair#1#2{\makebox[0.5\linewidth][c]{#1}\makebox[0.5\linewidth][c]{#2}}
  \begin{tabularx}{\linewidth}{@{}Q{0.09\linewidth}@{\adaptersep}Q{0.06\linewidth}@{\adaptersep}Q{0.08\linewidth}@{\adaptersep}*{3}{Y@{\adaptersep}}Y@{}}
  \toprule
  \multicolumn{3}{c@{\adaptersep}}{Models} & xPatch & Amplifier & PatchTST & DLinear\\
  \midrule
  Dataset & Horizon & Variant & \adpair{MSE}{MAE} & \adpair{MSE}{MAE} & \adpair{MSE}{MAE} & \adpair{MSE}{MAE}\\
  \midrule
  \multirow{6}{*}{PJM}  &  \multirow{3}{*}{24}  &  Ori.  &  \adpair{0.084}{0.177}  &  \adpair{0.090}{0.194} &  \adpair{0.107}{0.216}  &  \adpair{0.109}{0.215}\\
    &   &  +MLP  &  \adpair{0.077}{0.168}  &  \adpair{0.096}{0.208} &  \adpair{0.116}{0.239}  &  \adpair{0.096}{0.208}\\
    &   &  +Adapter  &  \adpair{\textbf{0.068}}{\textbf{0.159}}  &  \adpair{\textbf{0.076}}{\textbf{0.173}} &  \adpair{\textbf{0.092}}{\textbf{0.202}}  &  \adpair{\textbf{0.087}}{\textbf{0.193}}\\
  \cmidrule(l{0pt}r{0pt}){2-7}
    &  \multirow{3}{*}{360}  &  Ori.  &  \adpair{0.196}{0.270}  &  \adpair{0.210}{0.295} &  \adpair{0.191}{0.274}  &  \adpair{0.199}{0.285}\\
    &   &  +MLP  &  \adpair{0.131}{0.220}  &  \adpair{0.177}{0.285} &  \adpair{\textbf{0.149}}{0.279}  &  \adpair{0.164}{0.278}\\
    &   &  +Adapter  &  \adpair{\textbf{0.113}}{\textbf{0.209}}  &  \adpair{\textbf{0.122}}{\textbf{0.221}} &  \adpair{0.180}{\textbf{0.268}}  &  \adpair{\textbf{0.135}}{\textbf{0.233}}\\
  \midrule
  \multirow{6}{*}{Energy}  &  \multirow{3}{*}{24}  &  Ori.  &  \adpair{0.107}{0.252}  &  \adpair{0.108}{0.254} &  \adpair{\textbf{0.108}}{\textbf{0.254}}  &  \adpair{0.106}{0.248}\\
    &   &  +MLP  &  \adpair{0.092}{0.240}  &  \adpair{0.138}{0.306} &  \adpair{0.239}{0.390}  &  \adpair{\textbf{0.085}}{\textbf{0.230}}\\
    &   &  +Adapter  &  \adpair{\textbf{0.077}}{\textbf{0.217}}  &  \adpair{\textbf{0.077}}{\textbf{0.217}} &  \adpair{0.109}{0.264}  &  \adpair{0.098}{0.244}\\
  \cmidrule(l{0pt}r{0pt}){2-7}
    &  \multirow{3}{*}{360}  &  Ori.  &  \adpair{0.231}{0.376}  &  \adpair{0.250}{0.399} &  \adpair{0.291}{0.423}  &  \adpair{0.214}{0.367}\\
    &   &  +MLP  &  \adpair{0.204}{0.367}  &  \adpair{0.328}{0.472} &  \adpair{0.214}{0.363}  &  \adpair{0.263}{0.416}\\
    &   &  +Adapter  &  \adpair{\textbf{0.154}}{\textbf{0.319}}  &  \adpair{\textbf{0.132}}{\textbf{0.294}} &  \adpair{\textbf{0.152}}{\textbf{0.313}}  &  \adpair{\textbf{0.210}}{\textbf{0.362}}\\
  \midrule
  \multirow{6}{*}{Sdwpfh1}  &  \multirow{3}{*}{24}  &  Ori.  &  \adpair{0.700}{0.579}  &  \adpair{1.111}{0.816} &  \adpair{0.677}{0.638}  &  \adpair{0.736}{0.721}\\
    &   &  +MLP  &  \adpair{0.524}{0.505}  &  \adpair{0.576}{0.627} &  \adpair{\textbf{0.422}}{\textbf{0.505}}  &  \adpair{0.557}{0.613}\\
    &   &  +Adapter  &  \adpair{\textbf{0.429}}{\textbf{0.466}}  &  \adpair{\textbf{0.467}}{\textbf{0.548}} &  \adpair{0.435}{0.522}  &  \adpair{\textbf{0.488}}{\textbf{0.584}}\\
  \cmidrule(l{0pt}r{0pt}){2-7}
    &  \multirow{3}{*}{360}  &  Ori.  &  \adpair{0.882}{0.680}  &  \adpair{1.089}{0.823} &  \adpair{0.941}{0.807}  &  \adpair{0.829}{0.781}\\
    &   &  +MLP  &  \adpair{0.472}{0.504}  &  \adpair{0.497}{\textbf{0.569}} &  \adpair{0.513}{0.548}  &  \adpair{0.600}{0.635}\\
    &   &  +Adapter  &  \adpair{\textbf{0.363}}{\textbf{0.414}}  &  \adpair{\textbf{0.490}}{0.571} &  \adpair{\textbf{0.390}}{\textbf{0.492}}  &  \adpair{\textbf{0.384}}{\textbf{0.483}}\\
  \midrule
  \multirow{6}{*}{Colbun}  &  \multirow{3}{*}{10}  &  Ori.  &  \adpair{0.071}{\textbf{0.092}}  &  \adpair{0.077}{0.120} &  \adpair{0.082}{0.122}  &  \adpair{0.077}{0.135}\\
    &   &  +MLP  &  \adpair{0.090}{0.104}  &  \adpair{0.071}{0.121} &  \adpair{0.062}{0.122}  &  \adpair{0.069}{0.151}\\
    &   &  +Adapter  &  \adpair{\textbf{0.051}}{0.101}  &  \adpair{\textbf{0.049}}{\textbf{0.101}} &  \adpair{\textbf{0.047}}{\textbf{0.096}}  &  \adpair{\textbf{0.050}}{\textbf{0.094}}\\
  \cmidrule(l{0pt}r{0pt}){2-7}
    &  \multirow{3}{*}{30}  &  Ori.  &  \adpair{0.230}{0.289}  &  \adpair{0.227}{0.301} &  \adpair{0.201}{0.287}  &  \adpair{0.318}{0.359}\\
    &   &  +MLP  &  \adpair{0.217}{0.315}  &  \adpair{0.275}{0.370} &  \adpair{0.417}{0.496}  &  \adpair{0.245}{0.285}\\
    &   &  +Adapter  &  \adpair{\textbf{0.174}}{\textbf{0.236}}  &  \adpair{\textbf{0.172}}{\textbf{0.240}} &  \adpair{\textbf{0.147}}{\textbf{0.216}}  &  \adpair{\textbf{0.167}}{\textbf{0.235}}\\
  \bottomrule
  \end{tabularx}
\end{table*}
The four forecasting backbones are evaluated on PJM, Energy, Sdwpfh1, and Colbun at two horizons each, giving 32 backbone--task comparisons. \TableRef{tab:fuexoadapter_generality} separates short- and long-horizon results, comparing no future fusion (Ori.), ordinary two-layer MLP fusion (+MLP), and FuExoAdapter (+Adapter). Each +Adapter model trains within its host backbone's pipeline, retaining backbone optimization and loss settings on PJM, Energy, and Sdwpfh1, and FuExoMLP's settings on Colbun. Thus, even at $\alpha=0$, results can differ across backbones and from standalone FuExoMLP.

\section{Extended task-regime and alignment analyses}
\label{app:task_regime_details}

\begin{figure*}[width=\textwidth,pos=tp]
\rmfamily
  \centering
  \includegraphics[width=0.86\textwidth]{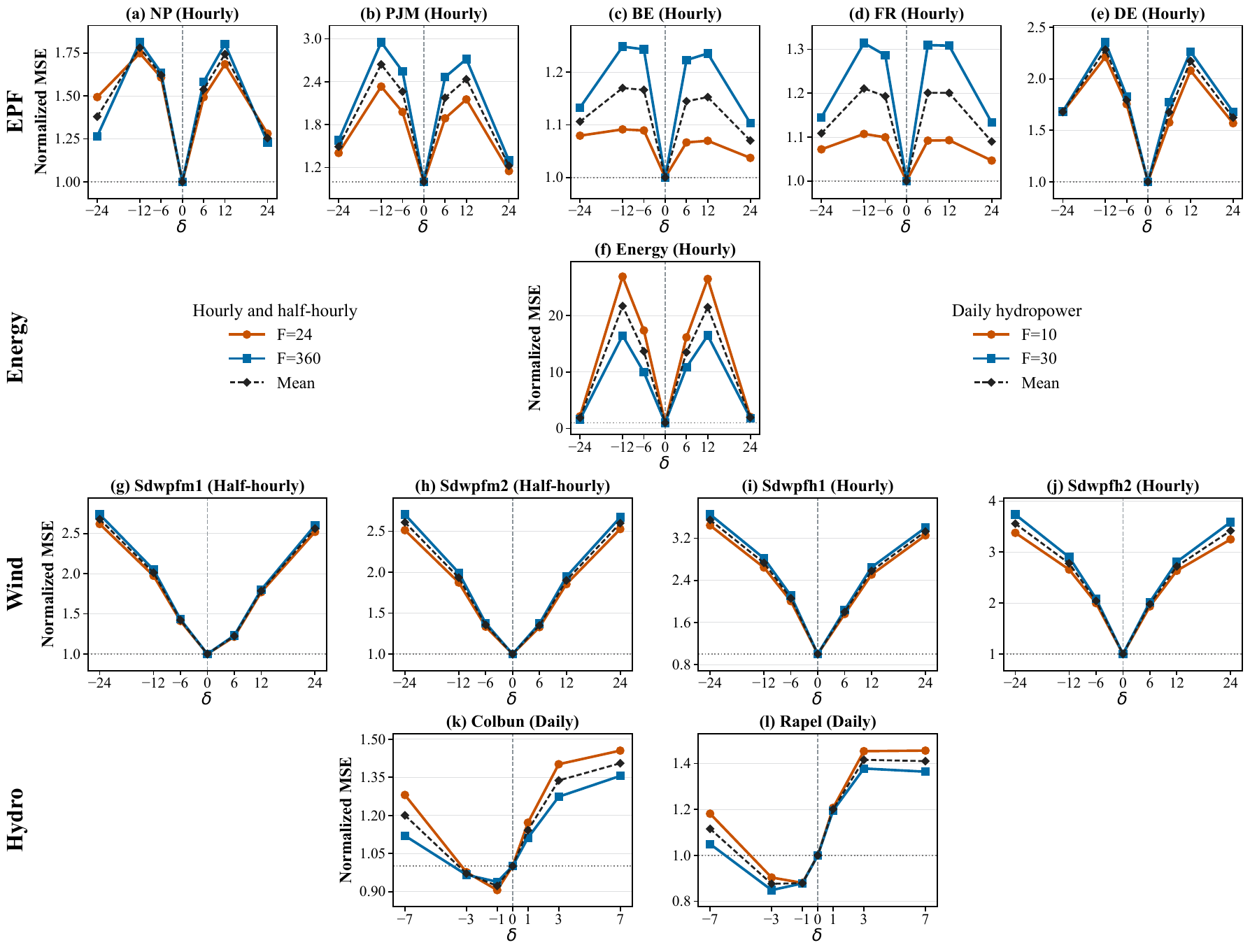}
  \caption{Normalized MSE under shifts of the future covariates on all 12 datasets. At each shift, the dashed curve shows the mean normalized MSE across both horizons. Shifts are measured in sampling steps.}
  
  \label{fig:alignment_full}
\end{figure*}

\subsection{Full-benchmark alignment}
\label{app:alignment}
For each task, we evaluate the deterministic main checkpoint (seed 2021) while shifting only the future covariate window at test time, which reproduces the main MSE and MAE at $\delta=0$ across all 24 tasks. We apply $\delta\in\{-24,-12,-6,0,6,12,24\}$ to hourly and half-hourly datasets and $\delta\in\{-7,-3,-1,0,1,3,7\}$ to daily hydropower datasets, clipping out-of-range starts to the nearest valid index. \FigureRef{fig:alignment_full} normalizes MSE by its $\delta=0$ value.

\subsection{Correlation and domain diagnostics}
\label{app:corr}

\begin{figure*}[width=\textwidth,pos=tp]
\rmfamily
  \centering
  \includegraphics[width=0.86\textwidth]{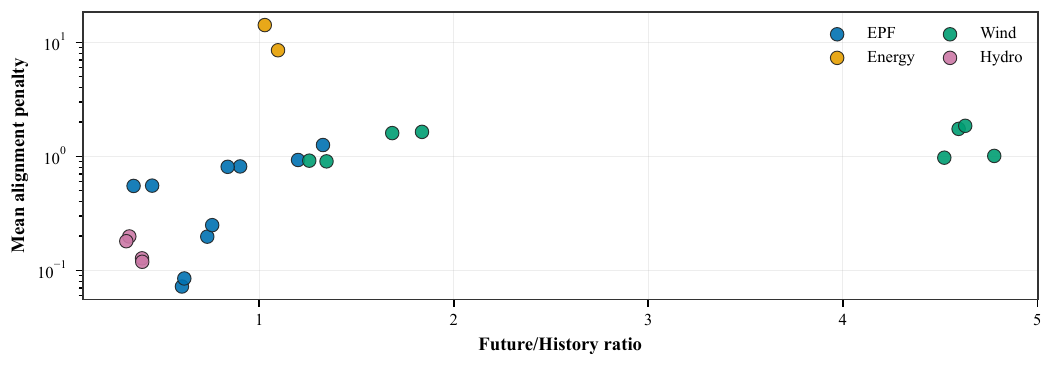}
  \caption{Mean alignment penalty (log scale) versus the Future/History ratio. Each point represents one dataset--horizon pair.}
  
  \label{fig:corr}
\end{figure*}
For the correlation--alignment comparison (\FigureRef{fig:corr}), we use the same rolling test windows as in the forecasting evaluation for each dataset--horizon task and compute absolute Pearson correlations among historical targets, prediction-window future exogenous variables, and future targets. Recent-history correlation uses the last historical lag, while the best-lag history score averages the strongest target-target correlation over historical lags for each future step. Same-time exogenous correlation averages the strongest same-step target-exogenous correlation at each future step. For each future step, the shift-tolerant exogenous score takes the largest absolute correlation over channels and valid within-window offsets $|\delta|\le S$, then averages over steps; $S=7,23,24,24$ for $F=10,24,30,360$, respectively. The Future/History ratio divides this score by the best-lag history score per task before group averaging. We distinguish the mean and maximum penalties over the evaluated nonzero shifts:
\begin{equation}
\begin{aligned}
P_{\mathrm{mean}}&=\mathbb{E}_{\delta\ne0}[\mathrm{NormMSE}(\delta)]-1,\\
P_{\mathrm{max}}&=\max_{\delta\ne0}\mathrm{NormMSE}(\delta)-1.
\end{aligned}
\label{eq:alignment_penalties}
\end{equation}

\begin{table}[pos=tp]
\rmfamily\footnotesize
\centering
\caption{Domain sensitivity. (a) Spearman correlations of the Future/History ratio with MSE gain and rank, and reductions in mean error relative to DAG. (b) Domain averages of task-level metrics. The alignment penalty is $P_{\mathrm{mean}}$. Lower ranks are better.}
\label{tab:task_regime_leave_domain}
\label{tab:corr}
\setlength{\tabcolsep}{3pt}
\renewcommand{\arraystretch}{1.12}
\begin{minipage}[t]{\linewidth}
\centering
\textbf{(a) Leave-domain-out check}\par\smallskip
\setlength{\tabcolsep}{1.5pt}
\begin{tabular*}{\linewidth}{@{\extracolsep{\fill}}lrrrrr@{}}
\toprule
Sample & Tasks & \multicolumn{2}{c}{Spearman $\rho_s$} & \multicolumn{2}{c}{Reduction (\%)}\\
\cmidrule(lr){3-4}\cmidrule(l){5-6}
 & & Gain & Rank & MSE & MAE\\
\midrule
All tasks & 24 & 0.609 & -0.513 & 15.71 & 11.47\\
w/o EPF & 14 & 0.802 & -0.626 & 28.21 & 19.39\\
w/o Energy & 22 & 0.592 & -0.494 & 15.71 & 11.94\\
w/o Wind & 16 & -0.035 & -0.155 & 0.85 & 0.17\\
w/o Hydro & 20 & 0.770 & -0.494 & 16.35 & 11.73\\
\bottomrule
\end{tabular*}
\end{minipage}\par\medskip
\begin{minipage}[t]{\linewidth}
\centering
\textbf{(b) Domain-level diagnostics}\par\smallskip
\setlength{\tabcolsep}{2pt}
\begin{tabularx}{\linewidth}{@{}lYYYYY@{}}
\toprule
Group & Tasks & \makecell{MSE gain\\over DAG\\(\%)} & \makecell{Future/\\History\\ratio} & \makecell{Align.\\penalty} & \makecell{MSE\\rank}\\
\midrule
EPF & 10 & -2.28 & 0.78 & 0.55 & 1.90\\
Energy & 2 & 12.55 & 1.06 & 11.37 & 1.00\\
Wind & 8 & 30.14 & 3.08 & 1.33 & 1.00\\
Hydro & 4 & 8.88 & 0.36 & 0.16 & 1.75\\
\bottomrule
\end{tabularx}
\end{minipage}
\end{table}
Here $P_{\mathrm{mean}}$ averages normalized MSE over the six nonzero shifts minus one, whereas \SectionRef{sec:task_alignment} relates $P_{\mathrm{max}}$ to MSE gain over DAG. In \TableRef[(a)]{tab:task_regime_leave_domain}, task errors are averaged within each subset before computing percentage reductions relative to DAG; excluding wind power lowers the ratio--gain correlation to $-0.035$. \TableRef[(b)]{tab:corr} reports within-domain averages of task-level percentage gains alongside $P_{\mathrm{mean}}$ (also plotted in \FigureRef{fig:corr}), where mean penalty is highest for Energy, followed by wind power, electricity prices, and hydropower.

\paragraph{Uncertainty and diagnostic scope.}
For the four associations in \SectionRef{sec:task_alignment}, we resample the 12 datasets with replacement 2,000 times, retaining both horizons of each sampled dataset. The 2.5th and 97.5th percentiles of the bootstrap correlations give the interval endpoints. We compute the correlation scores after fitting, using observed future targets.

\section*{CRediT authorship contribution statement}
\textbf{Chenhao Shi:} Conceptualization, Methodology, Software, Formal analysis, Writing - original draft, Project administration;
\textbf{Chun Zhang:} Supervision, Resources, Funding acquisition, Writing - review \& editing;
\textbf{Wenhao Zhang:} Validation, Visualization, Formal analysis, Writing - review \& editing;
\textbf{Guozhen Zhang:} Methodology, Data curation, Investigation, Visualization, Writing - review \& editing;
\textbf{Shaoxiong Pang:} Validation, Investigation, Writing - review \& editing;
\textbf{Yuhan Wu:} Software, Data curation, Investigation, Writing - review \& editing;
\textbf{Changxia Gao:} Software, Data curation, Investigation, Writing - review \& editing;
\textbf{Qingsong~Wen:} Resources, Writing - review \& editing;
\textbf{Ke Xiong:} Resources, Writing - review \& editing.

\section*{Declaration of competing interest}
The authors declare that they have no known competing financial interests or personal relationships that could have appeared to influence the work reported in this paper.

\section*{Data and code availability}
The 12 public benchmark datasets used in this study are available through the DAG benchmark \parencite{dag2026}:
\newline
\url{https://github.com/decisionintelligence/DAG}.

The province-level load dataset was provided by an industry partner and is not publicly available due to confidentiality restrictions. Dataset descriptions and evaluation protocols are given in \AppendixRef{app:dataset_details}.

Code and configurations for the main forecasting experiments will be open-sourced upon acceptance.

\section*{Acknowledgments}
This work was supported by the National Key R\&D Program of China (Grant No. 2023YFB4302500). The funder provided financial support only and had no role in study design, data collection, analysis or interpretation, manuscript preparation, or the decision to submit this manuscript.

\section*{Declaration of generative AI and AI-assisted technologies in the manuscript preparation process}
The authors used OpenAI Codex to edit the text, format the manuscript in LaTeX, and write scripts for ablation, input corruption, and alignment analyses and for plotting the results. The authors reviewed and edited the content and take full responsibility for the article.

\printbibliography[title={References}]
\end{document}